\pdfoutput=1
\documentclass[11pt]{article}

\usepackage[preprint]{acl}   \usepackage{times}
\usepackage{latexsym}
\usepackage[T1]{fontenc}
\usepackage[utf8]{inputenc}
\usepackage{microtype}
\IfFileExists{inconsolata.sty}{\usepackage{inconsolata}}{}
\usepackage{graphicx}
\usepackage{booktabs}
\usepackage{multirow}
\usepackage{amsmath,amssymb}
\usepackage[table]{xcolor}
\usepackage{tikz}
\usetikzlibrary{positioning,arrows.meta,fit,backgrounds,patterns}

\newif\ifshowgaps
\showgapstrue   
\definecolor{gapred}{HTML}{C0392B}
\definecolor{todoorange}{HTML}{D35400}
\definecolor{tbdgray}{HTML}{8C8C8C}

\ifshowgaps
  \newcommand{\gap}[1]{\textcolor{gapred}{\textbf{[GAP: #1]}}}
  \newcommand{\todo}[1]{\textcolor{todoorange}{[TODO: #1]}}
  
\else
  \newcommand{\gap}[1]{}
  \newcommand{\todo}[1]{}
  
\fi

\newcommand{\relex}{GLiNER-Relex}
\newcommand{\frkg}{FinReflectKG}

\newcommand{\gliformer}{GLiFormer}

\title{Benchmarking and Distilling\\an LLM-Built 10-K Knowledge Graph}

\author{Andrii Shatokhin \\
  LGT Bank, Zurich, Switzerland\thanks{\ The views expressed are the author's own and do not necessarily reflect those of LGT Bank.} \\
  \texttt{andreshat1@gmail.com}}

\begin{document}
\maketitle

\begin{abstract}
Knowledge graphs of SEC 10-K filings are increasingly built by large language model (LLM) pipelines that are costly to run and have so far been judged only by rules and other LLMs.
We build the first span-level benchmark for \frkg{}, an open LLM-built graph of S\&P~500 filings: we align its triples back to exact text spans and test on 49 companies never seen in training.
Only 52\% of the teacher's triples can be aligned to a span of the text they were extracted from; in a sample of the rest, about half are still supported in other words, while the others are wrong, reversed, or extracted from chunks with no content.
We then distil the aligned triples into a compact extractor.
Zero-shot, compact joint encoders do not reproduce the graph (at most 2.9 strict triple F1); fine-tuned on 76K passages, the multi-task encoder \gliformer{} reaches 31.0 against 28.0 for the span-pair model \relex{}, still 1.6--2.2 points ahead at the same learning rate (paired bootstrap), in linking entities rather than finding them.
Training on whole 1K-token chunks does not help: the teacher labels long inputs too sparsely, and the model learns to abstain.
Because every 10-K score measures agreement with the teacher's aligned triples, not correctness, we also check the extractor against human labels on five public financial benchmarks.
Merging separately trained adapters after training cannot keep both skills; training one LoRA adapter on the benchmarks while replaying 20\% of the 10-K data can.
Over three seeds, the 501M-parameter model stays above a \relex{} trained only for 10-K (30.2 vs.\ 28.8), exceeds the best published results on FIRE entities (86.9 vs.\ 85.4) and, on a slightly smaller released test set, KPI-EDGAR (29.0 vs.\ 22.7) with every seed, and matches it on FIN.
We release the model weights in two precisions.
\end{abstract}

\section{Introduction}
\label{sec:intro}

Annual reports filed with the U.S.\ Securities and Exchange Commission (Form 10-K) are among the most authoritative public descriptions of what a company depends on, whom it supplies, which regulations bind it and which risks it faces.
Turning these documents into a knowledge graph (KG) of typed entities and relations makes that information queryable across companies and years, and supports downstream uses such as multi-hop question answering \citep{arun2025multihop} and retrieval-augmented generation.

\paragraph{How it is solved today.}
Recent work builds such graphs with LLM pipelines.
\frkg{} \citep{arun2025finreflectkg} extracts schema-guided triples from 10-K filings with a reflection-based agent and evaluates them with rule checks and LLM judges; its public release covers S\&P~500 filings from 2014 to 2024.
These pipelines are flexible, but every document requires several autoregressive generation passes, and quality is measured without human ground truth: the authors note that ground-truth triples are unavailable and rely on LLM-as-a-judge comparisons instead \citep{arun2025finreflectkg,dimino2025evalbench}.
Extracting a fixed schema from a known document type is a narrow, repetitive task: it needs a model that does this one task reliably and cheaply over millions of passages, not the largest general model available.

In parallel, compact bidirectional encoders have become competitive for open-type extraction: GLiNER \citep{zaratiana2024gliner} matches spans against natural-language labels and outperforms ChatGPT on zero-shot NER, and \relex{} \citep{stepanov2026relex} and \gliformer{} \citep{stepanov2026gliformer} extend it to joint entity and relation extraction in one forward pass; \citet{stepanov2026relex} report about 70$\times$ the throughput of GPT-5-mini called through an API.
To our knowledge, no prior work (i) scores an LLM-built KG of SEC filings against the text at span level, (ii) measures what share of such a KG can be aligned to the filings and what the rest consists of, or (iii) distils it into such encoders and evaluates them on held-out companies and on established financial benchmarks.

\paragraph{This paper.}
We align \frkg{} triples back to the text, which gives the first span-level test of the graph on companies unseen in training, and distil the aligned triples into two compact joint encoders (overview in Appendix Figure~\ref{fig:pipeline}). Because the test measures agreement with the teacher, not correctness, we also check the distilled extractor on public financial benchmarks with human labels.
We address five questions:
\begin{description}
  \item[RQ1] Can a compact encoder distilled from LLM-extracted 10-K triples reproduce them on filings of unseen companies?
  \item[RQ2] Trained on the same data, which architecture extracts 10-K triples best, and is the difference due to the architecture or to the training recipe?
  \item[RQ3] Does a longer input unit (whole teacher chunks instead of 200-word windows) help?
  \item[RQ4] Does the best model, reduced to what the task needs, hold up on independent financial benchmarks, and at what size?
  \item[RQ5] Can one model serve 10-K extraction and these benchmarks together, and is merging after training or training with replay the better way to get it?
\end{description}

\paragraph{Contributions.}
\begin{itemize}
  \item The first span-level benchmark for \frkg{}: its triples aligned back to text and tested on unseen companies, with the share that can be aligned and silent issues in the released data (\S\ref{sec:alignment}, \S\ref{sec:analysis}).
  \item A controlled comparison of two compact joint encoders distilled from it (\S\ref{sec:results}), and evidence that whole-chunk training teaches the model to abstain (\S\ref{sec:context}).
  \item One adapter that adds four human-labelled financial benchmarks without losing 10-K, where merging after training fails (\S\ref{sec:onemodel}).
  \item A compact extractor released in two precisions (\S\ref{sec:release}).
\end{itemize}

\section{Background and Related Work}
\label{sec:background}

Appendix Table~\ref{tab:related} positions this work against the closest datasets and systems.

\paragraph{Financial IE.}
Supervised datasets for filings each cover one slice of the problem: numeric XBRL tags \citep{loukas2022finer}, KPIs and their values \citep{deusser2022kpiedgar}, relations between given entities \citep{kaur2023refind}, corporate relations in news and filings \citep{hamad2024fire} and Wikidata relations \citep{sharma2022finred}; domain pre-training \citep{araci2019finbert,yang2020finbert} adapts the encoder, but each task still needs its own labels.

\paragraph{LLM-built financial KGs.}
\frkg{} \citep{arun2025finreflectkg} extracts triples from 10-K filings with an LLM pipeline (Qwen2.5-72B, \citealp{qwen2025qwen25}; chunks of at most 2048 tokens; single-pass, multi-pass and reflection modes) and judges them with rule checks and LLM judges; the released data covers 743 S\&P~500 companies over 2014--2024 (about 17.5M triples) without stating which mode produced it.
EvalBench \citep{dimino2025evalbench} adds an LLM-as-judge protocol, and MultiHop \citep{arun2025multihop} uses such graphs for question answering; none reports human span-level ground truth or cost.

\paragraph{Compact encoders.}
GLiNER \citep{zaratiana2024gliner} matches span embeddings to label embeddings from a bidirectional encoder, typically DeBERTa-v3 \citep{he2023debertav3}; follow-ups add multi-task prompting \citep{stepanov2024multitask}, relation classification over given entities \citep{boylan2025glirel}, schema-driven extraction \citep{zaratiana2025gliner2} and domain suites \citep{yazdani2025biomed}.
\relex{} \citep{stepanov2026relex} extracts entities and relations jointly by scoring all spans and span pairs, trained on about 1M LLM-annotated web sentences.
\gliformer{} \citep{stepanov2026gliformer} tags tokens instead of enumerating spans, reads 4,096 tokens and shares one encoder, further pre-trained with replaced-token detection \citep{shtopko2026modernelectra}, among several task heads (eight in the v1.5 checkpoint we use). Neither has been compared with the other or evaluated on financial text.

\paragraph{Distillation.}
LLM labels have been distilled into small NER models \citep{zhou2024universalner,zhang2023llmaaa,yazdani2025biomed}, a biomedical KG into an 80M encoder \citep{belova2026graphmert}, and GPT-4 triples from financial news into a 7B model \citep{li2024findkg}; \citet{shah2024multidoc} build 10-K graphs with a distilled model without evaluating extraction. Silver labels are incomplete, so unlabelled spans are not reliable negatives \citep{li2021unlabeled}. Our silver data exists at corpus scale but in normalized form, so aligning it back to text is part of the method.

\paragraph{Adapting one model to several tasks.}
Task-specific updates such as LoRA adapters \citep{hu2022lora} can be merged after training, by averaging, task arithmetic, TIES or RegMean \citep{wortsman2022soups,ilharco2023taskarith,yadav2023ties,jin2023regmean}, or by interpolating with the base model \citep{wortsman2022wiseft}; the older alternative is to train on the new tasks while replaying old data \citep{rolnick2019replay}. We compare both routes (\S\ref{sec:onemodel}).

\section{Method}
\label{sec:method}

\subsection{Task}
Given a text window $x = (x_1,\dots,x_N)$, a set of entity types $\mathcal{Y}_E$ and relation types $\mathcal{Y}_R$ expressed as natural-language labels, the goal is to output typed spans $(i,j,e)$ with $e \in \mathcal{Y}_E$ and directed triples $\big((i,j,e),\, r,\, (k,l,e')\big)$ with $r \in \mathcal{Y}_R$, each with a confidence score.
We use a risk-focused subset of the \frkg{} schema, chosen by frequency in risk chunks: nine entity types and nine relation types (Appendix Table~\ref{tab:schema}).
\frkg{}'s \textsc{impacted\_by} is stored as \textsc{impacts} with head and tail swapped, so each relation has one direction.

\subsection{Data}
\label{sec:data}
We use \frkg{} chunks and triples of fiscal years 2014--2023 for training and 2024 for development and testing.
We keep chunks that contain at least one \textsc{risk\_factor} triple. We additionally label every chunk with its 10-K item from the item headings kept in the text and the order of the chunks (91\% agreement with blind LLM labels on 100 held-out chunks); only 26\% of the selected chunks come from Item~1A, so the selection is a broad sample of the filing rather than of risk factors only.
We discard table chunks (flattened onto one line in the released data; we detect them by markdown separators, 36.6\% of all chunks).
Companies are split by ticker into 636 training, 47 development and 49 test companies, so no company appears in both training and evaluation.
Chunks of up to 2048 tokens are cut into windows of at most 200 words at paragraph or sentence boundaries, and a triple is kept in a window only if both arguments fall inside it (statistics in Appendix Table~\ref{tab:data}).

\subsection{Aligning LLM triples to spans}
\label{sec:alignment}
\frkg{} stores entities in normalized, lowercased and lemmatized form (for example the filer as its ticker, \texttt{aapl}), so a triple does not identify a span.
Its relation codes are also not uniform: the released data mixes verb forms such as \textsc{face} and \textsc{faces}, or \textsc{supply} and \textsc{supplies}; we map each to its schema code, which recovers about 63K \textsc{faces} triples in the risk chunks of the three profiled years (2016, 2020, 2024) that an exact code match would drop.
For each argument we search the window, in order, for an \textbf{exact} match ignoring case, a \textbf{lemma} match after singular/plural normalization, the \textbf{filer} rule (the filer's ticker or name maps to the first \emph{we}, \emph{our}, \emph{us} or \emph{the Company}), and a \textbf{fuzzy} match (rapidfuzz partial similarity $\geq 90$, snapped to whole words, never for names under four characters).
A triple is kept only if both arguments align to spans of at most 12 words (the \relex{} span limit, applied to every system so all see the same labels).
Appendix Table~\ref{tab:alignment} and Figure~\ref{fig:alignment} report how many triples each step recovers, per type; on a sample of 2,000 risk chunks from 2016, 2020 and 2024, 51.6\% of triples have both arguments aligned.
To limit false negatives from incomplete teacher output, we keep windows with at least three aligned triples.

\subsection{Architectures}
\label{sec:model}

All systems take the labels as natural-language text, so they run zero-shot and fine-tune on the same windows unchanged. As a zero-shot reference, a pipeline finds spans with \texttt{gliner-bi-large-v2.0} and classifies every ordered pair with GLiREL \citep{boylan2025glirel}.

\paragraph{\relex{}: joint span-pair.}
We start from \texttt{gliner-relex-large-v1.0} \citep{stepanov2026relex} (467M parameters): a DeBERTa-v3-large encoder and a BiLSTM read the labels and the text together; every span of up to 12 words is scored against each entity label, and every ordered pair of kept entities against each relation label (Appendix~\ref{app:data}). We fine-tune all parameters with the authors' stage-2 recipe (3 epochs, learning rates $3{\times}10^{-6}$ for the encoder and $5{\times}10^{-6}$ elsewhere, $\alpha$-balanced cross-entropy; \citealp{lin2017focal}; Appendix~\ref{app:hparams}).

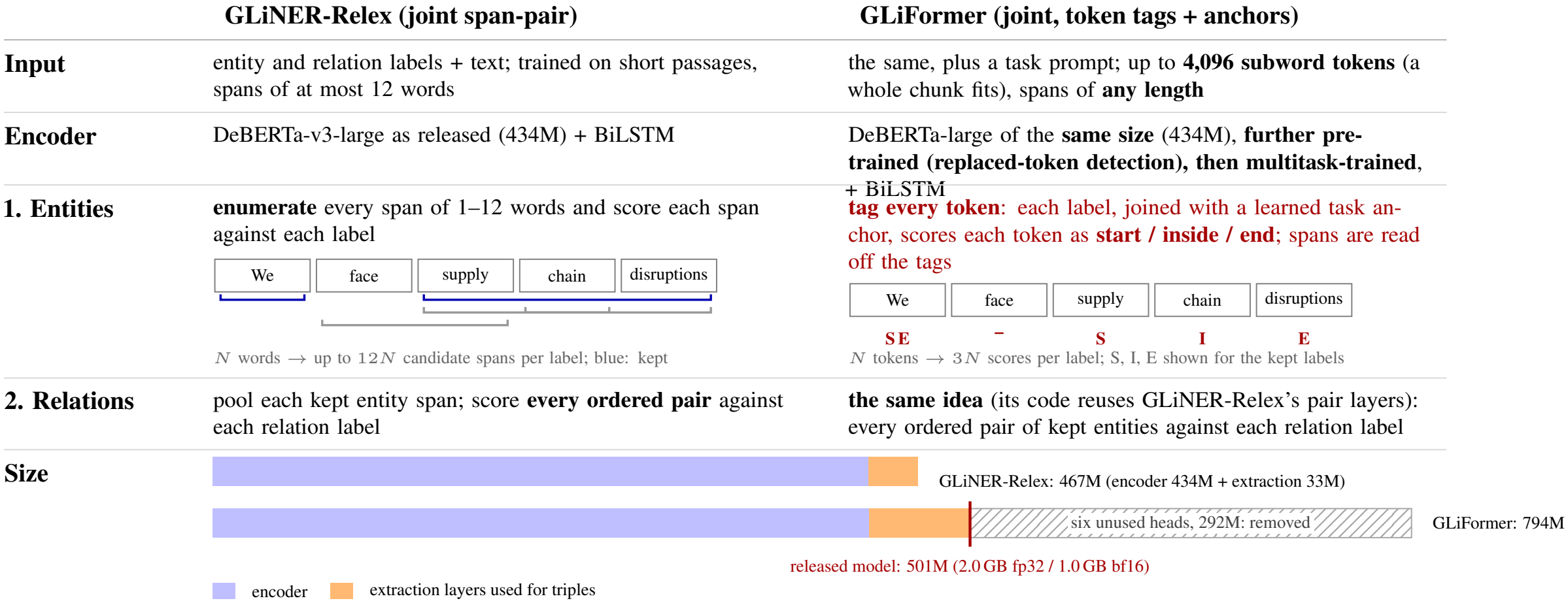
\begin{figure*}[t]
  \centering
  \resizebox{\textwidth}{!}{\begingroup
\renewcommand{\tiny}{\fontsize{5.5}{6.5}\selectfont}\renewcommand{\scriptsize}{\fontsize{7}{8.5}\selectfont}\renewcommand{\footnotesize}{\fontsize{8}{9.5}\selectfont}\begin{tikzpicture}[
  font=\scriptsize,
  >={Latex[length=1.4mm]},
  rowlab/.style={anchor=north west, font=\footnotesize\bfseries, text width=1.9cm, align=left, inner sep=0pt},
  cell/.style={anchor=north west, text width=6.3cm, align=left, inner sep=0pt},
  diff/.style={text=red!65!black},
  tok/.style={draw=black!50, fill=white, inner sep=1pt, minimum height=0.36cm, font=\tiny, anchor=west},
  tag/.style={font=\tiny\bfseries, anchor=north},
]
\node[anchor=west, font=\footnotesize\bfseries] at (2.3,0) {\relex{} (joint span-pair)};
\node[anchor=west, font=\footnotesize\bfseries] at (9.3,0) {\gliformer{} (joint, token tags + anchors)};
\draw[black!30] (0,-0.25) -- (15.9,-0.25);

\node[rowlab] at (0,-0.4) {Input};
\node[cell] at (2.3,-0.4) {entity and relation labels + text; trained on short passages, spans of at most 12 words};
\node[cell] at (9.3,-0.4) {the same, plus a task prompt; up to \textbf{4,096 subword tokens} (a whole chunk fits), spans of \textbf{any length}};
\draw[black!15] (0,-1.05) -- (15.9,-1.05);

\node[rowlab] at (0,-1.2) {Encoder};
\node[cell] at (2.3,-1.2) {DeBERTa-v3-large as released (434M) + BiLSTM};
\node[cell] at (9.3,-1.2) {DeBERTa-large of the \textbf{same size} (434M), \textbf{further pre-trained (replaced-token detection), then multitask-trained}, + BiLSTM};
\draw[black!15] (0,-1.85) -- (15.9,-1.85);

\node[rowlab] at (0,-2.0) {1.~Entities};
\node[cell] at (2.3,-2.0) {\textbf{enumerate} every span of 1--12 words and score each span against each label};
\foreach \w [count=\i] in {We,face,supply,chain,disruptions} {
  \node[tok, minimum width=1.05cm, anchor=center] (a\i) at ({2.85+(\i-1)*1.12}, -2.85) {\w};
}
\foreach \a/\b/\d/\c in {1/1/0.08/blue!70!black, 3/5/0.08/blue!70!black, 3/4/0.22/black!40, 2/3/0.36/black!40, 4/5/0.22/black!40} {
  \draw[\c, line width=0.7pt] ([xshift=2pt, yshift=-\d cm]a\a.south west) ++(0,0.06) -- ++(0,-0.06)
    -- ([xshift=-2pt, yshift=-\d cm]a\b.south east) -- ++(0,0.06);
}
\node[cell, text=black!60, font=\tiny] at (2.3,-3.68) {$N$ words $\rightarrow$ up to $12N$ candidate spans per label; blue: kept};
\node[cell, diff] at (9.3,-2.0) {\textbf{tag every token}: each label, joined with a learned task anchor, scores each token as \textbf{start / inside / end}; spans are read off the tags};
\foreach \w/\t [count=\i] in {We/S{\,}E,face/--,supply/S,chain/I,disruptions/E} {
  \node[tok, minimum width=1.05cm, anchor=center] (g\i) at ({9.85+(\i-1)*1.12}, -3.12) {\w};
  \node[tag, text=red!65!black] at ({9.85+(\i-1)*1.12}, -3.34) {\t};
}
\node[cell, text=black!60, font=\tiny] at (9.3,-3.68) {$N$ tokens $\rightarrow$ $3N$ scores per label; S, I, E shown for the kept labels};
\draw[black!15] (0,-3.98) -- (15.9,-3.98);

\node[rowlab] at (0,-4.12) {2.~Relations};
\node[cell] at (2.3,-4.12) {pool each kept entity span; score \textbf{every ordered pair} against each relation label};
\node[cell] at (9.3,-4.12) {\textbf{the same idea} (its code reuses \relex{}'s pair layers): every ordered pair of kept entities against each relation label};
\draw[black!15] (0,-4.77) -- (15.9,-4.77);

\node[rowlab] at (0,-4.92) {Size};
\def\s{0.01667}
\fill[blue!25] (2.3,-4.85) rectangle ++({433.9*\s},-0.32);
\fill[orange!55] ({2.3+433.9*\s},-4.85) rectangle ++({32.7*\s},-0.32);
\node[anchor=west, font=\tiny] at ({2.3+466.6*\s+0.1},-5.13) {\relex{}: 467M (encoder 434M + extraction 33M)};
\fill[blue!25] (2.3,-5.42) rectangle ++({434*\s},-0.32);
\fill[orange!55] ({2.3+434*\s},-5.42) rectangle ++({67*\s},-0.32);
\fill[pattern=north east lines, pattern color=black!35] ({2.3+501*\s},-5.42) rectangle ++({292*\s},-0.32);
\draw[black!35] ({2.3+501*\s},-5.42) rectangle ++({292*\s},-0.32);
\node[anchor=west, font=\tiny] at ({2.3+793*\s+0.1},-5.58) {\gliformer{}: 794M};
\node[font=\tiny, text=black!75, fill=white, inner sep=1pt] at ({2.3+(501+146)*\s},-5.58) {six unused heads, 292M: removed};
\draw[red!65!black, line width=0.9pt] ({2.3+501*\s},-5.34) -- ++(0,-0.5) node[below, font=\tiny, text=red!65!black] {released model: 501M (2.0\,GB fp32 / 1.0\,GB bf16)};
\fill[blue!25] (2.3,-6.42) rectangle ++(0.25,0.18); \node[anchor=west, font=\tiny] at (2.6,-6.33) {encoder};
\fill[orange!55] (3.6,-6.42) rectangle ++(0.25,0.18); \node[anchor=west, font=\tiny] at (3.9,-6.33) {extraction layers used for triples};
\end{tikzpicture}
\endgroup}
  \caption{\relex{} and \gliformer{}, row by row; red: where \gliformer{} differs. Both use an encoder of the same size and score entity pairs the same way; \gliformer{} tags tokens instead of enumerating spans, reads longer inputs, and carries six more task heads, which we remove for release. Parameter counts measured on the released checkpoints.}
  \label{fig:arch}
\end{figure*}

\paragraph{\gliformer{}: joint anchor-based, multi-task.}
\gliformer{} \citep{stepanov2026gliformer} differs from \relex{} in three places (Figure~\ref{fig:arch}).
We use \texttt{gliformer-0.4b-v1.5} (794M parameters in total; ``0.4b'' names the encoder), a newer text-only checkpoint than the base and large models described by \citet{stepanov2026gliformer}, with eight task heads instead of six.
Its encoder has the same size (434M parameters) but is a DeBERTa-large further pre-trained with the replaced-token-detection recipe later described as ModernELECTRA \citep{shtopko2026modernelectra}, and then trained on a broad multitask mixture \citep{stepanov2026gliformer}; it reads up to 4,096 subword tokens.
It finds entities without enumerating spans: each entity label, combined with a learned task representation (the \emph{anchor}), scores every token as the start, inside or end of an entity of that type, and spans of any length are read off these tags.
Relations are scored as in \relex{}: the kept entity spans are pooled from their start and end tokens and every ordered pair is scored against every relation label (the implementation reuses \relex{}'s pair layers).
The eight heads (entities, joint relations, classification, structured output, normalization, calculation, sequence editing and embeddings) share the encoder; triple extraction runs only the first two.

We fine-tune with the authors' code: 3 epochs, learning rate $10^{-5}$, batch size 8, focal loss on relations ($\alpha{=}0.8$, $\gamma{=}2$); since this learning rate is higher than \relex{}'s, we also train \relex{} at $10^{-5}$ as a control.

\paragraph{Reduced model.}
For release, we delete the six heads that triple extraction never runs (292M parameters, 37\%), which leaves 501M parameters (2.0\,GB in fp32), 7\% more than \relex{}, with identical predictions.

\paragraph{Thresholds.}
For every system separately, the entity and relation thresholds are chosen on the development set by grid search (step 0.05) for strict triple F1 and applied once to the test set. \gliformer{}'s decoding becomes very slow below 0.5, so we decode at 0.5 and tune thresholds on the scores of the predictions it emits; the scores of emitted spans can fall below 0.5, so a tuned entity threshold under 0.5 (0.35 for one seed) is possible and changes development F1 by at most 0.1.

\section{Experimental Setup}
\label{sec:setup}

\paragraph{Systems.}
Both joint models are run zero-shot and fine-tuned on the same 15K windows (sampled once from fiscal 2014--2023) and on all 76K training windows; \relex{} is also trained on 1K and 5K windows, and \gliformer{} on the whole chunks the 15K windows were cut from (\S\ref{sec:context}). The pipeline runs zero-shot only. All systems receive the nine entity and nine relation labels of Appendix Table~\ref{tab:schema}.

\paragraph{Evaluation data.}
\emph{Silver test}: aligned \frkg{} triples for 1,135 windows from 49 companies never seen in training (fiscal 2024). It measures agreement with the teacher's aligned output, not correctness: teacher errors count against a model that avoids them, and the half of teacher triples that could not be aligned is missing, so silver scores are lower bounds used to compare systems on the same reference.
\emph{External benchmarks}: five public datasets with human labels (\S\ref{sec:transfer}), each with its own protocol; they are our test of correctness.

\paragraph{Metrics and statistics.}
\emph{Strict} entity F1 requires span and type to match exactly; strict triple F1 also requires relation type and direction, with both arguments strict-correct; \emph{relaxed} variants accept a span of the right type covering at least 50\% of the reference span. \emph{Calibration} is the expected calibration error (ECE; \citealp{guo2017calibration}) over emitted predictions, 10 bins. \emph{Throughput} is windows per second on one RTX~3090 at batch size 8 (median of three passes after a warm-up batch). Intervals are 95\% percentile bootstrap intervals over windows (1,000 resamples); fine-tuned results are the mean of seeds 13 and 42, and two systems are compared with a paired bootstrap on the same windows (2,000 resamples).

\paragraph{Selection.}
Every choice (thresholds, label wording, the learning rate and replay share of the shared adapter, merge weights) is made on development data; each test set is scored once per final system.

\paragraph{Implementation.}
Each run uses one NVIDIA RTX~3090 (24\,GB, 300\,W); \relex{} trains in bf16 with \texttt{gliner} 0.2.30, \gliformer{} in fp32 with the authors' code (PyTorch 2.8, \texttt{transformers} 5.22). A 76K run takes 4.2 hours (\relex{}) and 4.8 hours (\gliformer{}); we report only runs without the batches \gliformer{}'s trainer silently skips when out of memory. All experiments took about 90 GPU-hours. Hyperparameters are in Appendix~\ref{app:hparams}.

\section{Results}
\label{sec:results}

\begin{table*}[t]
\centering
\small
\setlength{\tabcolsep}{4.5pt}
\begin{tabular}{@{}llrrrrrrr@{}}
\toprule
 & & & \multicolumn{2}{c}{Entity F1} & \multicolumn{2}{c}{Triple F1} & & \\
\cmidrule(lr){4-5}\cmidrule(lr){6-7}
System & Training & Params & strict & relaxed & strict & relaxed & ECE $\downarrow$ & Windows/s $\uparrow$ \\
\midrule
\multicolumn{9}{@{}l}{\emph{Zero-shot}} \\
Pipeline (GLiNER-bi $\rightarrow$ GLiREL) & -- & -- & 17.3 & 21.6 & 0.2 & 0.3 & 42.6 & -- \\
\relex{} & -- & 467M & 28.0 & 32.3 & 2.9 & 3.8 & 61.7 & -- \\
\gliformer{} & -- & 794M & 20.3 & 25.7 & 0.8 & 1.6 & 59.9 & -- \\
\gliformer{} 0.8B (Qwen3.5) & -- & 1.29B & 21.6 & 27.3 & 0.2 & 0.5 & 58.8 & -- \\
\midrule
\multicolumn{9}{@{}l}{\emph{Fine-tuned on the same 15K windows}} \\
\relex{}, authors' learning rate & 15K & 467M & 51.8 & 54.0 & 25.6 & 27.2 & 46.7 & -- \\
\relex{}, learning rate $10^{-5}$ & 15K & 467M & 53.0 & 55.5 & 27.2 & 28.9 & 47.9 & -- \\
\gliformer{} & 15K & 501M & 53.0 & \textbf{56.3} & \textbf{28.7} & \textbf{31.3} & \textbf{34.7} & -- \\
\gliformer{} 0.8B (Qwen3.5) & 15K & 1.29B & 51.2$^\dagger$ & 54.3$^\dagger$ & 27.5$^\dagger$ & 30.0$^\dagger$ & 45.4$^\dagger$ & -- \\
\midrule
\multicolumn{9}{@{}l}{\emph{Fine-tuned on all 76K training windows}} \\
\relex{}, authors' learning rate & 76K & 467M & 53.5 & 56.0 & 28.0 & 29.7 & 47.5 & 40 \\
\relex{}, learning rate $10^{-5}$ & 76K & 467M & 54.1 & 56.6 & 28.8 & 30.6 & 48.4 & 40 \\
\gliformer{} & 76K & 501M & \textbf{54.2} & \textbf{57.8} & \textbf{31.0} & \textbf{33.8} & \textbf{35.5} & 16 \\
\gliformer{} + benchmark adapter (released) & 76K+4 & 501M & 53.0$^\dagger$ & 57.3$^\dagger$ & 29.9$^\dagger$ & 33.1$^\dagger$ & 37.5$^\dagger$ & 16 \\
\bottomrule
\end{tabular}
\caption{Silver test results (1,135 windows from 49 held-out companies, fiscal 2024): agreement with aligned \frkg{} triples. Thresholds tuned on development data per system. Fine-tuned rows are the mean of two seeds; $^\dagger$: one seed. \gliformer{} (0.4B) parameters after removing unused heads (identical predictions; 794M before); the 0.8B model is shown uncut (914M after the same cut). Throughput on one RTX~3090, batch size 8, measured for the 76K models in fp32 (\gliformer{} in bf16: 22). Released: one shared adapter for four public benchmarks with 20\% \frkg{} replay, merged into the weights (\S\ref{sec:onemodel}). Best value per block in bold.}
\label{tab:main}
\end{table*}

\paragraph{RQ1: does fine-tuning help?}
Yes, for every architecture, by a wide margin (Table~\ref{tab:main}).
Zero-shot, no system reaches 3 strict triple F1, although they find a fifth to a quarter of the teacher's entities; the nine risk-graph relations are not among those the released models handle well.
Fine-tuned on 15K windows, both joint models reach 25--29 triple F1; with all 76K windows, 28--31. Seeds differ by at most 1.0 point (Appendix~\ref{app:ci}); \relex{} has not saturated at 76K windows, and tuning its thresholds adds as much as five times more data (Appendix~\ref{app:size}).
With all data, \gliformer{} recovers 61\% of the teacher's aligned entities and 35\% of its aligned triples at 49\% and 28\% precision; these are lower bounds, since about half of the teacher's triples could not be aligned and a correct prediction of one counts as a false positive.

\paragraph{RQ2: which architecture?}
With each model's own recipe, \gliformer{} leads by 3.1 triple F1 at 15K windows and 3.0 at 76K (31.0 against 28.0; paired bootstrap $+$3.0, 95\% interval 1.9 to 4.1; Appendix Table~\ref{tab:paired}).
Part of this gap is the learning rate: trained at \gliformer{}'s $10^{-5}$ instead of its own $3{\times}10^{-6}$--$5{\times}10^{-6}$, \relex{} rises to 27.2 (15K) and 28.8 (76K).
The remaining gap is smaller but not noise: $+$1.6 (0.6 to 2.7) at 15K and $+$2.2 (1.2 to 3.2) at 76K.
It is entirely in linking: at the same learning rate both models find entities equally well (difference 0.0 and $+$0.1), and \gliformer{} links them more precisely (triple precision 27.9 against 24.4, recall 34.9 against 35.3).
The relation loss, label augmentation, training precision and \gliformer{}'s further pre-trained encoder still differ, so we attribute the gap to the model and its recipe together.
\gliformer{} is also better calibrated (ECE 35--36 against 47--48) and gains most on rarer, named types (products $+$7.8 F1, regulators $+$6.4, \textsc{operates\_in} $+$8.2; Appendix Table~\ref{tab:pertype}).
A larger \gliformer{} with the 0.8B Qwen3.5 decoder as encoder does not help (27.5 against 28.3 on the same 15K windows and seed, ECE 45), and the zero-shot pipeline is the weakest system (0.2): GLiREL has no ``no relation'' option.
\relex{} processes about 40 windows per second on one RTX~3090 and \gliformer{} 16 (22 in bf16), with no generation step; the \frkg{} pipeline runs a 72B-parameter LLM with one or more generation passes per chunk \citep{arun2025finreflectkg}.

\subsection{Longer inputs: whole chunks}
\label{sec:context}
Cutting the teacher's 1--1.3K-token chunks into 200-word windows loses 22\% of aligned triples. \gliformer{}'s 4K-token context can take a whole chunk, so we train it on the 13,009 chunks the 15K windows were cut from, with every aligned triple and the same recipe.
It does not help (Appendix Table~\ref{tab:chunks}).
Predicting on whole chunks and scoring the predictions on the test windows gives 14.7 triple F1; the same model predicting on windows gives 26.0, against 28.3 for the window-trained model.
The chunk-trained model has learned to abstain: it emits 2.0 triples per test window against 4.7 in the reference and 5.2 for the window-trained model, even though tuning on development data lowers its relation threshold to the 0.5 at which it decodes.

The cause is the density of the labels, not the length of the input: windows are kept only where the teacher labelled densely, and a whole chunk has 2.5 times fewer labels per word, so the model learns that entities and relations are rarer than they are (Appendix~\ref{app:chunks}).

\subsection{The released model}
\label{sec:release}
We release one model: \gliformer{} trained on all 76K windows, with the shared benchmark adapter of \S\ref{sec:onemodel} merged into its weights, reduced to its entity and joint-relation heads. It comes in two precisions: fp32 (501M parameters, 2.0\,GB; identical predictions to the full 794M-parameter model) and bf16 (1.0\,GB).\makeatletter\ifacl@anonymize\else\footnote{Model weights: fp32 at \url{https://huggingface.co/andreshat-research/gliformer-finkg-0.4b} and bf16 at \url{https://huggingface.co/andreshat-research/gliformer-finkg-0.4b-bf16}.}\fi\makeatother{}
In bf16 it changes about 2\% of predicted triples and scores within 0.3 points of fp32 (10-K 30.0 against 29.9; FIRE relations 67.4 against 67.7; KPI-EDGAR 28.4 against 28.3).
The six removed heads (classification, structured output, normalization, calculation, sequence editing, embeddings) are not needed for triple extraction; they could serve a first-pass analysis of filings, such as classifying a passage and filling a schema, which we leave to future work.

\section{Analysis}
\label{sec:analysis}

\subsection{How much of an LLM-built KG can be aligned to its text?}
Only half of the teacher's triples can be aligned to a span of the text they were extracted from (Appendix Table~\ref{tab:alignment}).
Named entities align well (13--18\% of regulator, agency and company mentions unaligned), largely through the filer rule: 76\% of company arguments are the filer's ticker.
Abstract types align worst: 54\% of macroeconomic conditions and risk factors and 47\% of regulations are not found as a span of at most 12 words, so the types that matter most for a risk graph are the least represented in training and the least reliable in silver scores.
Unaligned does not mean wrong. Of 100 random unaligned triples judged against their chunks by Claude Opus 5.5 (Appendix~\ref{app:judge}), 48 are supported by the text in other words or name the filer in a form the aligner misses, 40 are wrong and 12 unclear; the 12-word span limit explains none. The 52\% is therefore a lower bound on what the text supports.
Four properties of the released data remove or corrupt signal silently: tables are flattened onto one line (36.6\% of chunks), triples are emitted for chunks with no content (14 of the 100 unaligned triples come from empty chunks, tables of contents or bare headings), relation codes mix verb forms (\textsc{face}/\textsc{faces}; an exact match drops about 63K triples), and \textsc{negatively\_impacts}, a third of all triples, was never consistent with its sentence in a sample of 34 judged the same way (14 reversed, 16 casting the filer as harming its own metric), while the other relations were correct in 53 of 66 cases.

\subsection{Calibration and errors}
Fine-tuning lowers the expected calibration error from about 60 to 47--49 for \relex{} and 35--36 for \gliformer{}; in the most confident bin, 85\% of \gliformer{}'s predictions match the reference against 55\% for \relex{}.
For both models three in four false positives contain an argument that is not a reference entity, and \gliformer{}'s lead is in linking: fewer of its misses have both arguments found but the relation missed (26\% against 30\%).
Of 100 random \relex{} false positives judged against their passages, 83\% of those outside \textsc{negatively\_impacts} are supported by the text, so silver scores understate agreement with the text (Appendix~\ref{sec:errors}).

\subsection{Public financial benchmarks}
\label{sec:transfer}
To test whether the model is right rather than only close to its teacher, we evaluate on public benchmarks with human labels: FIRE \citep{hamad2024fire} and KPI-EDGAR \citep{deusser2022kpiedgar} for joint extraction, FiNER-ORD \citep{shah2023finerord} and FIN \citep{alvarado2015fin} for entities, and BUSTER \citep{zugarini2023buster}, entities in 8-K filings, which we never train on.
Each is scored with its own metric, zero-shot (its labels passed as text) and after training on its training split; full results are in Appendix Table~\ref{tab:transfer}.
Test sentences barely overlap with our 10-K training windows (13-grams: at most 0.5\%; BUSTER 2.2\%, mostly legal boilerplate).

\paragraph{Without training on the benchmark.}
The released \gliformer{} is the strongest compact model on entities (FiNER-ORD 63.4, close to Llama-3.1-405B at 63.9; FIRE entities 60.6), and the released \relex{} on FIRE relations (27.0, above few-shot GPT-3.5 at 16.5).
Training on \frkg{} narrows both: \gliformer{} falls to 4.9 on FIRE relations and 33.7 on entities, mostly finding the filer-like mentions it was trained on.
FIN (borrowers and lenders labelled as persons) and KPI-EDGAR (roles of numbers) follow conventions no model recovers without their data.

\paragraph{As a starting point.}
Fine-tuned on each benchmark, the released \gliformer{} is above every published system on FIRE and KPI-EDGAR (Table~\ref{tab:onemodel}; three seeds, every seed above the best published). Starting from the \frkg{} model is worse (FIRE relations 68.2, KPI-EDGAR 25.8): for \gliformer{}, risk-graph training is a specialisation, not a better starting point.

A LoRA adapter (1\% of the parameters) matches full fine-tuning on every benchmark within seed variation (Appendix~\ref{app:adapters}).

\subsection{One model for 10-K and the benchmarks}
\label{sec:onemodel}
\begin{table*}[t]
\centering
\footnotesize
\setlength{\tabcolsep}{5pt}
\definecolor{ours}{RGB}{255,243,214}
\resizebox{\textwidth}{!}{\begin{tabular}{@{}lccccccc@{}}
\toprule
 & \frkg{} 10-K & FiNER-ORD & FIN & \multicolumn{2}{c}{FIRE} & KPI-EDGAR & BUSTER \\
\cmidrule(lr){5-6}
System & triple F1 & ent.\ w-F1 & ent.\ F1 & ent.\ F1 & rel.\ F1 & rel.\ F1 & unseen \\
\midrule
\textbf{Best published} (one model per dataset) & none$^{*}$ & 87.9$^{\ddagger}$ / 76.5 & 82.7 & 85.4 & 68.9 & 22.7 & -- \\
\relex{} fine-tuned (ours, strongest 10-K baseline) & 28.8 & -- & -- & -- & -- & -- & -- \\
\midrule
\multicolumn{8}{@{}l}{\emph{Ours: \gliformer{}, one model per dataset}} \\
\gliformer{} trained on that dataset & \textbf{31.0} & 83.5 & \textbf{85.5}$^{\dagger}$ & \textbf{87.6} & \textbf{71.3} & \textbf{32.1} & 35.9 \\
\midrule
\multicolumn{8}{@{}l}{\emph{Ours: one model for all five datasets (10-K model + one shared adapter, 20\% 10-K replay)}} \\
\rowcolor{ours} \textbf{Released model} (seed 13) & 29.9 & 82.3 & 84.0 & 87.0 & 67.7 & 28.3 & 23.3 \\
\rowcolor{ours} \quad Same recipe, mean of 3 seeds & \textbf{30.2{\tiny\,$\pm$0.5}} & 82.3{\tiny\,$\pm$0.1} & 83.9{\tiny\,$\pm$1.2} & \textbf{86.9{\tiny\,$\pm$0.6}} & 67.4{\tiny\,$\pm$0.9} & \textbf{29.0{\tiny\,$\pm$0.6}} & 21.1{\tiny\,$\pm$1.9} \\
\rowcolor{ours} \quad $\Delta$ of the mean to best published & {\scriptsize first result} & {\scriptsize $-$5.6 / $+$5.8} & {\scriptsize $\approx$\,$+$1.2} & {\scriptsize $\blacktriangle$\,$+$1.5} & {\scriptsize $\triangledown$\,$-$1.5} & {\scriptsize $\blacktriangle$\,$+$6.3} & \\
10-K-preserving variant (lr $10^{-4}$) & 30.6 & 82.2 & 83.1 & 85.8 & 64.5 & 26.5 & 27.0 \\
\bottomrule
\end{tabular}}
\caption{Where we stand: test F1 against the best published result on each dataset. Bold: every seed above the best published result (10-K: above \relex{}); $\approx$: mean above, but one seed only equals it. $^{*}$No extraction score has been published for \frkg{}: its authors report rule compliance and LLM-judge preferences without reference triples \citep{arun2025finreflectkg,dimino2025evalbench}; our silver test on 49 unseen companies is the first, and \relex{} trained on the same data is the baseline to beat. Best published: FiNER-ORD RoBERTa \citep{lu2025finner}$^{\ddagger}$ / \citep{shah2023finerord}, FIN CRF \citep{alvarado2015fin}, FIRE SpERT and REBEL with curriculum training \citep{hamad2024fire}, KPI-EDGAR KPI-BERT \citep{deusser2022kpiedgar}; the released KPI-EDGAR data has 212 test sentences against 240 in that paper, so this comparison is approximate. $^{\ddagger}$Lenient word-level matching; 76.5 is the original paper's token-level score. $^{\dagger}$LoRA adapter (full fine-tuning 83.3). BUSTER is never trained on (released \gliformer{}: 35.9; \frkg{} model: 8.4). The released weights are seed 13; seeds 42 and 7 repeat the same recipe. Per-dataset \gliformer{} rows are means over seeds; the 10-K-preserving variant is one seed. All variants and confidence intervals: Appendix Table~\ref{tab:variants}.}
\label{tab:onemodel}
\end{table*}

\begin{figure}[t]
  \centering
  \includegraphics[width=\columnwidth]{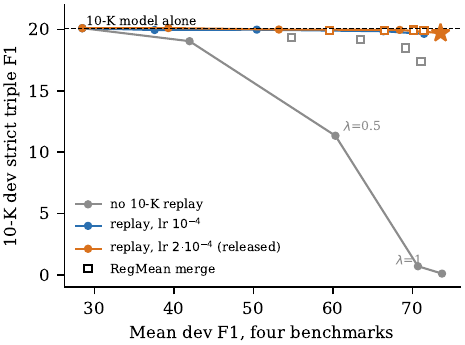}
  \caption{10-K score against benchmark mean (development data) for one shared adapter on the \frkg{} model, scaled from 0 (the \frkg{} model alone) to 1 (dots), and merged with RegMean (squares). Without replay every gain on the benchmarks is paid for on 10-K; with replay the 10-K score stays flat. 10-K is scored on the first 500 development windows, which understates the loss of the released adapter (full development set: 29.1 against 30.3).}
  \label{fig:tradeoff}
\end{figure}

A user needs one model that keeps the 10-K extraction it was trained for. We keep the \frkg{} model frozen and add one LoRA adapter for all four benchmarks. Table~\ref{tab:onemodel} sets the result against the best published systems; Figure~\ref{fig:tradeoff} and Appendix Table~\ref{tab:variants} show the trade-off behind it.

\paragraph{Without replay, the adapter erases 10-K.}
One adapter trained on the four benchmarks matches the per-benchmark models (mean 66.2 against 67.6; Appendix Table~\ref{tab:variants}) but takes the 10-K score from 31.1 to 0.0: the benchmarks never show the risk-graph labels, and the adapter learns to answer only theirs.
Merging after training does not fix this: scaling the adapter down leaves no useful middle point (Figure~\ref{fig:tradeoff}), RegMean still loses 2.7 development points on 10-K, and merging four separate adapters loses most of FIRE and all of KPI-EDGAR (Appendix~\ref{app:adapter}).

\paragraph{With replay, one adapter keeps both.}
Mixing 20\% \frkg{} windows into the adapter's training data \citep{rolnick2019replay} keeps the 10-K score at every adapter strength (Figure~\ref{fig:tradeoff}).
At learning rate $10^{-4}$ the loss on 10-K is not significant ($-$0.6, interval includes 0).
At $2{\cdot}10^{-4}$, best on development data, it gives up 1.2 points on 10-K for 2 points of benchmark mean, and, over three seeds of the same recipe, exceeds the best published results on KPI-EDGAR and FIRE entities with every seed and matches it on FIN (Table~\ref{tab:onemodel}); the KPI-EDGAR comparison is approximate, as the released test set has 212 of the original 240 sentences.
It still extracts 10-K triples on par with \relex{} trained only on them ($+$1.1 for the released seed, interval [$-$0.02, 2.2]; 29.9--30.8 over three seeds), and recovers BUSTER, which it never saw, from 8.4 to 20.0--23.3.
We release this model and report the $10^{-4}$ adapter as the 10-K-preserving alternative.
It stays below the per-benchmark models on FIRE relations ($-$3.6) and KPI-EDGAR ($-$3.8). Learning rate $3{\cdot}10^{-4}$ collapsed in long runs.

\section{Conclusion}
\label{sec:conclusion}
Only 52\% of \frkg{}'s triples can be aligned to the passages they were extracted from; about half of the rest is still supported by the text, and the remainder is wrong, reversed or extracted from chunks with no content.
The aligned triples are enough to distil a compact extractor: fine-tuned on 76K passages, \gliformer{} reaches 31.0 strict triple F1 on unseen companies, 1.6--2.2 points above \relex{} at the same learning rate.
These are agreement scores with the teacher, not correctness; on benchmarks with human labels, one shared adapter trained with 10-K replay exceeds the best published results on two and matches it on a third, where merging after training cannot keep both skills.
Three lessons transfer: check teacher data against its text; tune thresholds and learning rate before comparing architectures; and replay a specialised model's own data when adding tasks.
A human-labelled 10-K test set is the next step.

\section*{Limitations}
\begin{itemize}
  \item \textbf{Silver evaluation, no 10-K gold.} All 10-K comparisons are agreement with aligned teacher triples on held-out companies, not correctness. The reference misses the roughly half of teacher triples that could not be aligned and keeps teacher errors. Human labels enter only through the five public benchmarks, none of which uses the risk-graph schema; a human-verified 10-K test set is left for future work.
  \item \textbf{One recipe per architecture.} We use each model's recommended recipe plus one learning-rate control, not a full hyperparameter search per architecture; a larger search could change small gaps.
  \item \textbf{Unequal span limits.} Training and test labels keep only spans of at most 12 words for every system. \relex{} cannot predict longer spans; \gliformer{} has no limit, so it could extract longer entities, an advantage our labels do not measure.
  \item \textbf{Recipes not fully matched.} The learning-rate control equalizes one setting; the relation loss, label augmentation, training precision (bf16 for \relex{}, fp32 for \gliformer{}) and \gliformer{}'s decoding level still differ, and \gliformer{}'s encoder was further pre-trained and multitask-trained, so we cannot attribute the remaining gap or the calibration difference to the architecture alone. Neither model's learning rate was searched beyond this one control; \gliformer{} uses the value from its documentation, so a search could move either model by a point or two.
  \item \textbf{Teacher noise.} In a sample of 100 teacher triples, \textsc{negatively\_impacts} (about a third of all triples) was never consistent with its sentence. The encoder learns this pattern, and the silver reference rewards it. This sample, the 100 unaligned triples and the 100 false positives were judged by an LLM, not by human annotators (Appendix~\ref{app:judge}).
  \item \textbf{One teacher, one corpus.} All silver data comes from \frkg{}, extracted by a single LLM pipeline; teacher errors become training signal, and results may not transfer to other teachers or filing types (10-Q, 8-K). The extraction mode and model behind the released data are not documented.
  \item \textbf{Chunk selection.} We select chunks by the presence of risk-factor triples; section labels show this covers all of the filing, but biases the sample toward chunks the teacher already handled.
  \item \textbf{Rare types.} Types with few aligned training examples (government agencies, products, \textsc{regulates}, \textsc{supplies}) remain weak, and their test sets are small (6 to 131 items), so their per-type scores are imprecise.
  \item \textbf{Few seeds for the shared adapter.} The released recipe was repeated with three seeds (spread up to 1.2 points on the benchmarks, FIN; 1.0 on 10-K; 3.3 on BUSTER); the other adapter variants and the merges use one seed, so differences of a point between them are not reliable. The 10-K comparisons are paired tests on the same windows.
  \item \textbf{Untuned transfer recipe.} On the external benchmarks we use one recipe for every benchmark (10 epochs, no learning-rate search); the gap to specialised systems may partly reflect this, and published numbers come from the cited papers rather than our own runs.

  \item \textbf{Sentence-level relations only.} Relations across windows or filings are out of scope; we do not resolve entities across documents.
  \item \textbf{Hypothetical statements.} Risk factors describe what \emph{could} happen; neither the teacher nor our model marks modality.
\end{itemize}

\section*{Ethics and Licensing}
SEC filings are public documents.
\frkg{} is released under CC-BY-NC-4.0; we use it for non-commercial research and do not redistribute its triples.
We release the fine-tuned model under the same CC-BY-NC-4.0 licence.
\makeatletter\ifacl@anonymize\else The views expressed are the author's own and do not necessarily reflect those of LGT Bank.\fi\makeatother
Extracted relations describe company disclosures and should not be used as investment advice.

\bibliography{references}

\appendix
\makeatletter
\setlength{\@fptop}{0pt}
\setlength{\@dblfptop}{0pt}
\setlength{\@fpsep}{14pt}
\setlength{\@dblfpsep}{14pt}
\makeatother
\makeatletter
\renewenvironment{table}[1][]{\par\addvspace{\intextsep}\noindent\begin{minipage}{\columnwidth}\def\@captype{table}}{\end{minipage}\par\addvspace{\intextsep}}
\renewenvironment{figure}[1][]{\par\addvspace{\intextsep}\noindent\begin{minipage}{\columnwidth}\def\@captype{figure}}{\end{minipage}\par\addvspace{\intextsep}}
\makeatother

\section{Hyperparameters}
\label{app:hparams}
\begin{table}[h]
\centering
\scriptsize
\setlength{\tabcolsep}{2pt}
\begin{tabular}{@{}p{1.55cm}p{2.85cm}p{2.85cm}@{}}
\toprule
Setting & \relex{} & \gliformer{} \\
\midrule
Base checkpoint & \texttt{gliner-relex-large-v1.0} & \texttt{gliformer-0.4b-v1.5} \\
Learning rate & $3{\times}10^{-6}$ enc.\ / $5{\times}10^{-6}$ other & $10^{-5}$ all \\
 \quad control run & $10^{-5}$ / $10^{-5}$ & -- \\
Batch size & 4 $\times$ 2 accum.\ (eff.\ 8) & 4 $\times$ 2 (chunks: 1 $\times$ 8) \\
Warmup & 5\% & 5\% \\
Epochs & 3 & 3 \\
Loss (relations) & focal, $\alpha{=}0.75$, $\gamma{=}0$ & focal, $\alpha{=}0.8$, $\gamma{=}2$, weight 3 \\
Label augmentation & 50\% of windows & none \\
Max span width & 12 words & none (labels: 12 words) \\
Input & $\leq$ 200 words, $\geq$ 3 triples & same (or whole chunk) \\
Thresholds & dev grid, step 0.05 & dev grid; decoding at 0.5 \\
Precision & bf16 & fp32 \\
Seeds & 13, 42 & 13, 42 \\
\bottomrule
\end{tabular}
\caption{Fine-tuning hyperparameters. \relex{}: stage-2 values from \citet{stepanov2026relex}; \gliformer{}: the authors' training-code defaults and documented example values. \gliformer{} has no span-width limit at inference; its \texttt{max\_width} setting only samples negative spans when span representations are on, which they are not in this checkpoint.}
\end{table}

\section{Confidence intervals}
\label{app:ci}
\begin{table}[t]
\centering
\small
\setlength{\tabcolsep}{4pt}
\begin{tabular}{@{}llcc@{}}
\toprule
Data & \relex{} lr & $\Delta$ triple F1 & $\Delta$ entity F1 \\
\midrule
15K & authors' & $+3.2$ & $+1.2$ \\
    &          & {\scriptsize [2.0, 4.3]} & {\scriptsize [0.4, 2.0]} \\
15K & $10^{-5}$ & $+1.6$ & $\phantom{+}0.0$ \\
    &          & {\scriptsize [0.6, 2.7]} & {\scriptsize [$-0.8$, 0.7]} \\
76K & authors' & $+3.0$ & $+0.7$ \\
    &          & {\scriptsize [1.9, 4.1]} & {\scriptsize [$-0.1$, 1.4]} \\
76K & $10^{-5}$ & $+2.2$ & $+0.1$ \\
    &          & {\scriptsize [1.2, 3.2]} & {\scriptsize [$-0.6$, 0.8]} \\
\bottomrule
\end{tabular}
\caption{\gliformer{} minus \relex{}: paired bootstrap of the difference in strict F1 on the silver test set, with 95\% intervals (2,000 resamples of the 1,135 windows, the same windows for both systems; seeds pooled). lr: \relex{}'s learning rate, its authors' or $10^{-5}$ like \gliformer{}.}
\label{tab:paired}
\end{table}

\begin{table}[h]
\centering
\footnotesize
\setlength{\tabcolsep}{3pt}
\begin{tabular}{@{}lrrr@{}}
\toprule
Run (tuned) & Entity F1 & Triple F1 & 95\% CI \\
\midrule
\multicolumn{4}{@{}l}{\emph{\relex{}, authors' learning rate}} \\
1K, seed 13 & 45.2 & 18.7 & [17.4, 20.0] \\
1K, seed 42 & 45.3 & 18.7 & [17.5, 19.9] \\
5K, seed 13 & 49.3 & 24.0 & [22.3, 25.4] \\
5K, seed 42 & 49.2 & 23.9 & [22.4, 25.4] \\
15K, seed 13 & 52.0 & 25.4 & [23.7, 27.0] \\
15K, seed 42 & 51.7 & 25.8 & [24.1, 27.4] \\
76K, seed 13 & 53.1 & 28.1 & [26.4, 29.7] \\
76K, seed 42 & 53.9 & 27.9 & [26.0, 29.4] \\
\midrule
\multicolumn{4}{@{}l}{\emph{\relex{}, learning rate $10^{-5}$}} \\
15K, seed 13 & 53.3 & 27.5 & [25.8, 29.1] \\
15K, seed 42 & 52.8 & 26.9 & [25.2, 28.4] \\
76K, seed 13 & 54.7 & 29.1 & [27.4, 30.6] \\
76K, seed 42 & 53.5 & 28.6 & [27.0, 30.1] \\
\midrule
\multicolumn{4}{@{}l}{\emph{\gliformer{}}} \\
15K, seed 13 & 53.2 & 28.3 & [26.6, 29.8] \\
15K, seed 42 & 52.7 & 29.2 & [27.6, 30.9] \\
76K, seed 13 & 54.5 & 31.1 & [29.3, 32.7] \\
76K, seed 42 & 53.9 & 30.9 & [29.2, 32.6] \\
\midrule
\multicolumn{4}{@{}l}{\emph{\gliformer{}, trained on whole chunks}} \\
15K, seed 13 (chunks) & 41.8 & 14.7 & [12.8, 16.4] \\
15K, seed 13 (windows) & 50.8 & 26.0 & [24.2, 27.7] \\
\bottomrule
\end{tabular}
\caption{Every fine-tuned run: strict F1 on the silver test set with tuned thresholds and the 95\% bootstrap interval of triple F1 (1,000 resamples of windows). Chunk-trained \gliformer{} is run with whole chunks as input (chunks) and with the windows of all other runs (windows); both are scored on the same test windows.}
\label{tab:seeds}
\end{table}

\section{Training-set size and thresholds}
\label{app:size}
\begin{figure}[t]
  \centering
  \includegraphics[width=\columnwidth]{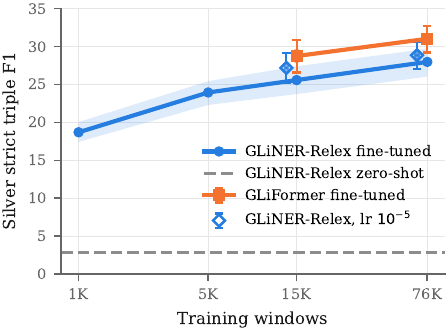}
  \caption{Silver strict triple F1 against the number of training windows (log scale), with thresholds tuned on development data. Line: \relex{}, mean of two seeds (dots), band: range of their 95\% bootstrap intervals; dashed line: \relex{} zero-shot; squares: \gliformer{} (mean of two seeds, with 95\% intervals); hollow diamond: \relex{} at learning rate $10^{-5}$.}
  \label{fig:learning}
\end{figure}

For \relex{}, triple F1 keeps rising with more training windows: from 18.7 (1K) to 23.9 (5K), 25.6 (15K) and 28.0 (76K) (Figure~\ref{fig:learning}); per doubling of the data the gain falls from about 2.2 points between 1K and 5K to about 1 point from 5K on, and has not stopped.
Entity F1 rises less (45.3 to 53.5): entity spans are learned from few examples, relations need more.
For \relex{}, training choices matter as much as data: tuning one entity and one relation threshold on development data adds 6.9 triple F1 at 76K (Appendix Table~\ref{tab:thresholds}), and raising the learning rate adds 1.1--1.6, each comparable to a fivefold increase in training windows.
With the default thresholds of \citet{stepanov2026relex}, \relex{} predicts about four times as many triples as the reference contains (19 against 4.7 per window with all data), with 13\% precision.
\gliformer{} depends less on thresholds: with its default of 0.5 for both it scores 28.9, and tuning adds 2.1 points.
Its decoding becomes very slow below 0.5, so we decode at 0.5 and tune on the scores of what it emits; an entity threshold below 0.5 (0.35 for seed 42) then removes almost nothing (at most 0.1 development F1). Part of its insensitivity to thresholds is therefore by construction, and its zero-shot row may be lower than decoding at a lower level would give.

\section{Why whole chunks do not help}
\label{app:chunks}
\begin{table}[t]
\centering
\small
\setlength{\tabcolsep}{4pt}
\begin{tabular}{@{}lrr@{}}
\toprule
 & Windows & Chunks \\
\midrule
Units in training data & 76,217 & 53,106 \\
Words per unit (mean) & 200 & 824 \\
Entities per 100 words & 2.84 & 1.09 \\
Triples per 100 words & 2.36 & 0.97 \\
Labelled share of entity pairs & 20.1\% & 14.6\% \\
\midrule
\multicolumn{3}{@{}l}{\emph{\gliformer{} 15K, seed 13, silver test (triple F1)}} \\
Predict on windows & 28.3 & 26.0 \\
Predict on whole chunks & -- & 14.7 \\
Triples per test window & 5.2 & 2.0 \\
\bottomrule
\end{tabular}
\caption{Label density of the two training units, and \gliformer{} trained on each. Columns are the training unit; the reference has 4.7 triples per test window. Chunks carry 2.5 times fewer labels per word, and the chunk-trained model predicts less than half as many triples.}
\label{tab:chunks}
\end{table}

The cause is the density of the labels, not the length of the input.
Windows are kept only if they contain at least three aligned triples, so they are the densely labelled parts of each chunk; a whole chunk also contains the stretches where the teacher labelled little or nothing.
Per 100 words, chunks carry 2.6 times fewer entity labels and 2.4 times fewer triples than windows, and the labelled share of entity pairs falls from 20\% to 15\%.
Everything unlabelled is a negative: an entity the teacher did not extract is trained as ``not an entity'' on every one of its tokens, and a related pair it did not connect as ``no relation''.
The model therefore learns that entities and relations are rarer than they are, and carries this prior to the test windows, which, like the training windows, are selected to be dense.
Prediction on whole chunks loses most, because there the learned prior meets inputs with even more candidate pairs.

Longer context can only be tested with labels that are dense over the whole input (for example, an LLM pass that labels every chunk exhaustively), or with a loss that ignores tokens and pairs the teacher did not judge.
\gliformer{}'s training code supports masking the loss of fields whose targets are known to be incomplete, which we leave to future work.

\section{Calibration and errors}
\label{sec:errors}
\begin{figure}[h]
  \centering
  \includegraphics[width=\columnwidth]{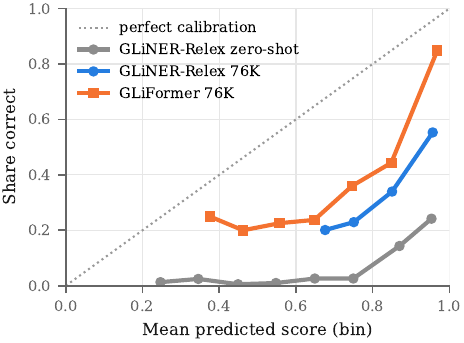}
  \caption{Reliability of emitted predictions (entities and triples, silver test, tuned thresholds): share matching the reference per confidence bin. The diagonal is perfect calibration.}
  \label{fig:calibration}
\end{figure}

\paragraph{Calibration.}
Fine-tuning lowers the expected calibration error of emitted predictions from 61.7 (zero-shot) to 46.7--49.1 for \relex{}, and from 59.9 to 34.5--36.1 for \gliformer{}. Raising \relex{}'s learning rate does not change it (47.4--48.3); the relation loss (focal $\gamma{=}2$ for \gliformer{}, which is known to affect calibration), the training precision and the architecture still differ, and we do not separate them. In the most confident bin, 85\% of \gliformer{}'s predictions match the reference against 55\% for \relex{} (Appendix Figure~\ref{fig:calibration}). Scores still remain far from calibrated against the silver reference: a confidence of 0.9 does not mean a 90\% chance of matching a teacher triple, consistent with the overconfidence reported for GLiNER NER models \citep{chaganti2026ondevice}.
Part of this gap may come from the incompleteness of the reference rather than from overconfidence (\S\ref{sec:errors}, Appendix~\ref{app:examples}).

\paragraph{Error analysis.}
We assign every disagreement of the two 76K models with the silver reference to an automatic category (Appendix Table~\ref{tab:errors}; seeds pooled).
For both, three in four false positives contain an argument that is not a reference entity (\relex{} 77\%, \gliformer{} 76\%), and another 11\% link two reference entities that the reference does not connect.
\gliformer{} makes 3\% fewer false positives and 5\% fewer false negatives, and the difference is in linking: among its missed reference triples, fewer have both arguments found but the relation missed (26\% against 30\%), and fewer of its false positives pick the wrong relation for the right pair (5.3\% against 7.0\%).
Its token-tagged entities pay a small price at the boundaries: span-boundary (3.5\% against 2.0\%) and entity-type errors (3.8\% against 2.6\%) are more frequent; reversed directions are equally rare (0.6\%).
The incompleteness of the reference shows across windows for both models: from windows with four reference entities to windows with nine or more, triple recall stays at 30--36\%, while precision roughly doubles (\relex{} 18\% to 37\%, \gliformer{} 21\% to 41\%), because the reference of a four-entity window holds about three triples against five predicted (Appendix Table~\ref{tab:breakdown}). \gliformer{}'s lead is largest in the common four- and five-entity windows (+3.2 and +4.9 F1).
To estimate how many of these disagreements are errors, we sampled 100 of \relex{}'s false positives at random and had Claude Opus 5.5 judge each against its passage, as for the teacher sample in \S\ref{sec:analysis}.
All 35 \textsc{negatively\_impacts} false positives repeat the teacher's pattern (22 cast the filer as impacting its own metric, 11 reversed, 2 unsupported), while 54 of the other 65 (83\%) are supported, typically triples the teacher left out, such as (\emph{climate change}, impacts, \emph{our}).
For \relex{}, silver scores therefore understate agreement with the text for every relation except \textsc{negatively\_impacts}, where teacher and encoder share the same error; the \gliformer{} example in Appendix~\ref{app:examples} shows the same pattern.
For \relex{}, from 15K to 76K windows missed triples that lack an argument fall by 13\% and those with both arguments rise by 18\%: with more data the bottleneck moves from finding entities to linking them. \gliformer{} links better, so a larger share of its remaining misses (75\%) are entities it did not find.

\section{Benchmark results in full}
\label{app:transfer}
\begin{table*}[t]
\centering
\footnotesize
\setlength{\tabcolsep}{5pt}
\begin{tabular}{@{}lccccc@{}}
\toprule
 & FiNER-ORD & FIN & \multicolumn{2}{c}{FIRE} & KPI-EDGAR \\
\cmidrule(lr){4-5}
System & ent.\ (w-F1) & ent.\ F1 & ent.\ F1 & rel.\ F1 & rel.\ F1 \\
\midrule
\multicolumn{6}{@{}l}{\emph{Trained on the benchmark (published)}} \\
RoBERTa-large \citep{shah2023finerord} & 76.5 & -- & -- & -- & -- \\
RoBERTa, word-level matching \citep{lu2025finner} & \textbf{87.9}$^\ddagger$ & -- & -- & -- & -- \\
CRF \citep{alvarado2015fin} & -- & 82.7 & -- & -- & -- \\
SpERT \citep{hamad2024fire,deusser2022kpiedgar} & -- & -- & 84.6 & 67.4 & 21.0 \\
PL-Marker \citep{hamad2024fire} & -- & -- & 83.8 & 67.0 & -- \\
REBEL \citep{hamad2024fire} & -- & -- & -- & 68.3 & -- \\
GPT-3.5, fine-tuned \citep{hamad2024fire} & -- & -- & 81.5 & 57.5 & -- \\
KPI-BERT \citep{deusser2022kpiedgar} & -- & -- & -- & -- & 22.7 \\
\midrule
\multicolumn{6}{@{}l}{\emph{Trained on the benchmark (ours, 10 epochs, recipe of \S\ref{sec:model}; mean $\pm$ s.d.\ over seeds)}} \\
\relex{} $\rightarrow$ benchmark & -- & -- & 79.7$_{\pm0.4}$ & 63.6$_{\pm0.5}$ & 22.8$_{\pm1.4}$ \\
\relex{} on \frkg{} $\rightarrow$ benchmark & -- & -- & 81.1$_{\pm0.7}$ & 64.5$_{\pm0.4}$ & 23.5$_{\pm0.4}$ \\
\gliformer{} $\rightarrow$ benchmark & 83.5$_{\pm0.4}$ & 83.3$_{\pm2.5}$ & 87.6$_{\pm0.3}$ & \textbf{71.3}$_{\pm0.4}$ & \textbf{32.1}$_{\pm1.7}$ \\
\gliformer{} + LoRA adapter $\rightarrow$ benchmark & 83.5$_{\pm0.3}$ & \textbf{85.5}$_{\pm0.5}$ & \textbf{87.7}$_{\pm0.7}$ & 71.1$_{\pm1.0}$ & 31.3$_{\pm1.0}$ \\
\gliformer{} on \frkg{} $\rightarrow$ benchmark & 83.1$_{\pm0.4}$ & 84.6$_{\pm1.3}$ & 87.3$_{\pm0.4}$ & 68.2$_{\pm0.9}$ & 25.8$_{\pm0.4}$ \\
\gliformer{} on \frkg{} + shared adapter (released) & 82.3 & 84.0 & 87.0 & 67.7 & 28.3 \\
\midrule
\multicolumn{6}{@{}l}{\emph{No training on the benchmark}} \\
GPT-4o \citep{shah2023finerord} & \textbf{66.9} & -- & -- & -- & -- \\
Llama-3.1-405B \citep{shah2023finerord} & 63.9 & -- & -- & -- & -- \\
GPT-3.5, few-shot \citep{hamad2024fire} & -- & -- & 56.7 & 16.5 & -- \\
CRF trained on CoNLL \citep{alvarado2015fin} & -- & 17.2 & -- & -- & -- \\
\relex{} & 58.7 & 31.3 & 59.9 & \textbf{27.0} & 0.0 \\
\relex{} on \frkg{} & 55.5 & 16.8 & 48.8 & 11.1 & 0.0 \\
\gliformer{} & 63.4 & 13.1 & \textbf{60.6} & 18.6 & 0.2 \\
\gliformer{} on \frkg{} & 56.1 & \textbf{37.0} & 33.7 & 4.9 & 0.0 \\
\bottomrule
\end{tabular}
\caption{Transfer to financial benchmarks with human labels: test F1 in each benchmark's own metric (FiNER-ORD: support-weighted F1 over PER/LOC/ORG; others: strict micro F1). Our label wording and thresholds are chosen on each validation split. Published numbers are copied from the cited papers; for FIRE they are standard fine-tuning, as ours (with curriculum learning \citet{hamad2024fire} report SpERT 85.4 / 68.1 and REBEL 68.9). KPI-EDGAR: the released data has 212 test sentences against 240 in the paper, so its comparison is approximate. Bold: best per column among systems trained on the benchmark, and among systems that are not. ``On \frkg{}'': fine-tuned on all 76K training windows (seed 13). \gliformer{} decodes at 0.5 (\S\ref{sec:model}). LoRA adapter: rank 16 on the encoder and both task heads, 8M trainable parameters (1\%), 31\,MB. Released: one shared adapter with 20\% \frkg{} replay, one seed (\S\ref{sec:onemodel}). FiNER-ORD: the 76.5 of \citet{shah2023finerord} is token-level (ours: 88.0 token-level, 83.5 entity-level); $^\ddagger$\citet{lu2025finner} match words leniently, so their score is an upper reference. FIN: FinBen \citep{xie2024finben} reports 83 for FLANG-BERT and few-shot GPT-4 on a re-chunked version with a different test set.}
\label{tab:transfer}
\end{table*}

\section{What the benchmarks ask, and what adapters change}
\label{app:adapters}
\begin{table}[t]
\centering
\footnotesize
\setlength{\tabcolsep}{3pt}
\resizebox{\columnwidth}{!}{\begin{tabular}{@{}llrrrr@{}}
\toprule
Data & Source & Ent. & Rel. & Train & Words \\
\midrule
\frkg{} (ours) & 10-K risk sections & 9 & 9 & 76K & 200 \\
FIRE & 10-K filings, news & 13 & 18 & 2,117 & 30 \\
KPI-EDGAR & EDGAR reports & 11 & 1 & 827 & 39 \\
FiNER-ORD & financial news & 3 & -- & 3,262 & 25 \\
FIN & SEC loan agreements & 4 & -- & 1,032 & 36 \\
\bottomrule
\end{tabular}}
\caption{One domain, five tasks. Ent./Rel.: entity and relation types; Train: training windows; Words: mean words per window. FIRE types mix entities with values (\emph{money}, \emph{date}, \emph{quantity}) and events (\emph{action}); KPI-EDGAR's types are roles of numbers (\emph{current year value}, \emph{prior year value}) linked to a KPI by a single relation; FiNER-ORD and FIN are person / location / organization, with FIN's parties to a loan labelled as persons.}
\label{tab:benchnature}
\end{table}

\begin{table}[t]
\centering
\footnotesize
\setlength{\tabcolsep}{3pt}
\resizebox{\columnwidth}{!}{\begin{tabular}{@{}lrrrrr@{}}
\toprule
 & \multicolumn{3}{c}{Encoder layers} & \multicolumn{2}{c}{Head} \\
\cmidrule(lr){2-4}\cmidrule(lr){5-6}
Adapter & 0--7 & 8--15 & 16--23 & entity & relation \\
\midrule
\multicolumn{6}{@{}l}{\emph{Size of the weight change (Frobenius norm)}} \\
FIRE & 13.1 & 13.5 & 10.5 & 6.2 & 7.8 \\
KPI-EDGAR & 7.6 & 6.8 & 5.6 & 7.6 & 4.5 \\
FiNER-ORD & 16.4 & 14.5 & 12.7 & 10.0 & 0 \\
FIN & 8.5 & 6.6 & 5.7 & 7.4 & 0 \\
All four, one adapter & 35.9 & 31.3 & 23.3 & 15.7 & 13.3 \\
\midrule
\multicolumn{6}{@{}l}{\emph{Agreement between adapters (cosine of the changes)}} \\
any two benchmarks & 0.00 & 0.00 & 0.00--0.01 & 0.01--0.09 & 0.00 \\
one adapter vs.\ each & 0.00--0.02 & 0.01--0.04 & 0.00--0.02 & 0.02--0.15 & 0.00--0.04 \\
\bottomrule
\end{tabular}}
\caption{Where each benchmark's LoRA adapter (rank 16, base \gliformer{}, seed 13) changes the model: weight change $\frac{\alpha}{r}BA$ of every adapted layer, grouped by encoder depth and head. The two entity-only benchmarks leave the relation head untouched. ``All four, one adapter'': one adapter trained on the four training sets mixed.}
\label{tab:deltas}
\end{table}

\paragraph{One domain, different tasks.}
The benchmarks share the domain but not the task (Table~\ref{tab:benchnature}).
\frkg{} asks for risk-graph relations between companies, risks and regulations in 200-word passages of risk sections.
FIRE asks for business facts in single sentences of filings and news, with values, dates and events as entities and 18 relations, from \emph{has value} to \emph{subsidiary of}.
KPI-EDGAR asks which number in a sentence is this year's, last year's or a component of a KPI: its entity types are roles of numbers, and its one relation links a KPI to its value.
FiNER-ORD and FIN ask only for persons, locations and organizations, in news and in loan agreements; FIN's convention of labelling the borrower and lender as persons is learned only from its data.
A model that does well on all of them has to represent financial text generally, not one labelling scheme.

\paragraph{Adapters instead of full fine-tuning.}
A LoRA adapter of rank 16 on the encoder and both task heads (8M trainable parameters, 1\% of the model, 31\,MB) matches full fine-tuning on every benchmark within seed variation (Table~\ref{tab:transfer}: FIRE relations 71.1 vs.\ 71.3, KPI-EDGAR 31.3 vs.\ 32.1, FiNER-ORD 83.5 for both) and exceeds it on FIN (85.5 vs.\ 83.3, the best published 83.6), where full fine-tuning varies most across seeds.
Because the base stays frozen, each adapter is a separate, inspectable change to the model.
Table~\ref{tab:deltas} shows where each one acts.
Most of the change is in the lower and middle encoder layers rather than near the heads: adapting to a benchmark changes how the model reads the text more than how it labels it.
The size of the change mostly tracks the amount of training (all runs are 10 epochs): FiNER-ORD, with the most windows, changes the encoder most, KPI-EDGAR and FIN least; KPI-EDGAR changes the entity head as much as FIN does with fewer windows, plausibly because its number-role types are new to the model. The two entity-only benchmarks leave the relation head exactly as it was.
The changes of different benchmarks are almost orthogonal in every part of the encoder (cosine $\le$0.01); they overlap only in the entity head, which all four train (up to 0.09).
In a space of this size, unrelated directions are partly expected by chance, so orthogonality alone does not show that the benchmarks do not interfere; what it does show is that each benchmark writes its own change rather than pushing a shared one further.
One adapter trained on all four mixed is not their sum either: its change is about 2.5 times larger and nearly orthogonal to each (cosine $\le$0.15), and it gives up about 3 points on FIRE relations and FIN against the per-benchmark adapters (68.4 and 82.2).

\section{Data and the two extractors}
\label{app:data}
\begin{figure*}[t]
  \centering
  \resizebox{\textwidth}{!}{\begingroup
\renewcommand{\tiny}{\fontsize{5}{6}\selectfont}\renewcommand{\scriptsize}{\fontsize{7}{8}\selectfont}\renewcommand{\footnotesize}{\fontsize{8}{9.5}\selectfont}\begin{tikzpicture}[
  font=\scriptsize,
  >={Latex[length=1.5mm]},
  panel/.style={font=\footnotesize\bfseries, anchor=west, inner sep=0pt},
  stepnote/.style={anchor=north west, inner sep=0pt, align=left},
  tok/.style={draw=black!50, fill=white, inner sep=1.2pt, minimum height=0.38cm, anchor=west, font=\tiny},
  lab/.style={tok, fill=orange!12, draw=orange!60!black},
  rel/.style={tok, fill=violet!10, draw=violet!60!black},
  spc/.style={tok, fill=black!6},
  box/.style={draw=black!60, rounded corners=2pt, align=center, fill=white, anchor=north west, inner sep=2.5pt},
  cellbase/.style={draw=black!25, minimum width=0.48cm, minimum height=0.32cm, inner sep=0pt, font=\tiny},
]
\node[panel] at (0,5.45) {(a) LLM extraction (teacher)};
\node[box, text width=3.3cm, fill=black!4] (llmin) at (0,5.1)
  {\emph{``We face supply chain\\disruptions in China.''}\\[-1pt]{\tiny (filer: Apple)}};
\node[box, text width=3.3cm] (llm) at (0,4.0)
  {An LLM writes triples as text,\\token by token, in 1+ passes};
\node[box, text width=3.3cm, align=left, font=\tiny\ttfamily] (llmout) at (0,3.05)
  {(aapl, faces,\\\ \ supply chain disruption)\\(aapl, operates\_in, china)};
\draw[->] (llmin) -- (llm);
\draw[->] (llm) -- (llmout);
\node[stepnote, text width=3.45cm, text=red!60!black, font=\tiny] at (0,2.0)
  {$\times$ strings, not positions: \texttt{aapl} and\\\phantom{$\times$} \emph{disruption} are not in the text\\[1pt]
   $\times$ must be searched back; only 52\%\\\phantom{$\times$} of triples align (\S\ref{sec:alignment})\\[1pt]
   $\times$ no confidence score per triple\\[1pt]
   $\times$ cost grows with output length};

\draw[black!25, dashed] (3.65,0.15) -- (3.65,5.55);

\begin{scope}[xshift=3.9cm]
\node[panel] at (0,5.45) {(b) Span-based joint extraction (\relex{}): one forward pass};

\node[lab] (l1) at (0,4.95) {\texttt{[ENT]}\,company};
\node[lab, right=0.5pt of l1] (l2) {\texttt{[ENT]}\,risk factor};
\node[lab, right=0.5pt of l2] (l3) {\texttt{[ENT]}\,country};
\node[rel, right=0.5pt of l3] (r1) {\texttt{[REL]}\,faces};
\node[rel, right=0.5pt of r1] (r2) {\texttt{[REL]}\,operates in};
\node[spc, right=0.5pt of r2] (sep) {\texttt{[SEP]}};
\node[tok, right=0.5pt of sep] (t1) {We};
\node[tok, right=0.5pt of t1] (t2) {face};
\node[tok, right=0.5pt of t2] (t3) {supply};
\node[tok, right=0.5pt of t3] (t4) {chain};
\node[tok, right=0.5pt of t4] (t5) {disruptions};
\node[tok, right=0.5pt of t5] (t6) {in};
\node[tok, right=0.5pt of t6] (t7) {China};

\node[box, fill=blue!5, draw=blue!60!black, minimum width=12.0cm, text width=11.8cm, inner sep=1.5pt] (enc) at (0,4.42)
  {DeBERTa-v3 encoder + BiLSTM: one vector per entity label ($q_e$), relation label ($h_r$) and word ($h_1 \dots h_N$)};
\foreach \n in {l1,l2,l3,r1,r2,t1,t2,t3,t4,t5,t6,t7}
  \draw[->, black!45] (\n.south) -- (\n.south |- enc.north);

\node[stepnote] at (0,3.75) {\textbf{1. Enumerate spans}: every run of 1--12 words $(i,j)$};
\foreach \w [count=\i] in {We,face,supply,chain,disruptions,in,China} {
  \node[tok, anchor=center, minimum width=0.72cm] (w\i) at ({0.38+(\i-1)*0.78}, 3.05) {\w};
  \node[font=\tiny, text=black!50] at ({0.38+(\i-1)*0.78}, 3.35) {\i};
}
\foreach \a/\b/\d/\c in {1/1/0.10/blue!70!black, 3/5/0.10/blue!70!black, 7/7/0.10/blue!70!black,
                         3/4/0.26/black!40, 2/3/0.42/black!40, 5/7/0.42/black!40} {
  \draw[\c, line width=0.8pt]
    ([xshift=2pt, yshift=-\d cm]w\a.south west) ++(0,0.07) -- ++(0,-0.07)
    -- ([xshift=-2pt, yshift=-\d cm]w\b.south east) -- ++(0,0.07);
}
\node[stepnote, text width=5.75cm] at (0,2.36)
  {Each span is encoded from its first and last word and its width, $s_{ij} = \mathrm{FFN}([h_i; h_j]) + w_{j-i}$; $N$ words give at most $12N$ candidates, all scored at once. Blue: spans kept in step 2.};

\begin{scope}[xshift=5.95cm]
  \node[stepnote, text width=2.9cm] at (0,3.75) {\textbf{2. Span $\times$ entity type}\\$\sigma(s_{ij}^{\top} q_e) \geq \tau_E$};
  \foreach \c [count=\k] in {company,risk factor,country}
    \node[rotate=40, anchor=south west, font=\tiny, inner sep=1pt] at ({1.38+(\k-1)*0.48}, 2.62) {\c};
  \foreach \r [count=\i] in {We, supply chain, s.c.\ disruptions, China, face supply}
    \node[anchor=east, font=\tiny] at (1.36, {2.46-(\i-1)*0.32}) {\r};
  \foreach \i/\k/\v in {1/1/97,1/2/2,1/3/1, 2/1/3,2/2/31,2/3/1, 3/1/2,3/2/91,3/3/1,
                        4/1/4,4/2/2,4/3/95, 5/1/1,5/2/6,5/3/0} {
    \pgfmathtruncatemacro{\sh}{\v*0.7}
    \ifnum\v>60
      \node[cellbase, fill=blue!\sh, text=white, font=\tiny\bfseries] at ({1.6+(\k-1)*0.48}, {2.46-(\i-1)*0.32}) {.\v};
    \else
      \node[cellbase, fill=blue!\sh] at ({1.6+(\k-1)*0.48}, {2.46-(\i-1)*0.32}) {.\ifnum\v<10 0\fi\v};
    \fi
  }
\end{scope}

\begin{scope}[xshift=9.05cm]
  \node[stepnote, text width=2.95cm] at (0,3.75) {\textbf{3. Entity pair $\times$ relation}\\$\sigma(p_{ab}^{\top} h_r) \geq \tau_R$};
  \foreach \c [count=\k] in {faces,operates in}
    \node[rotate=40, anchor=south west, font=\tiny, inner sep=1pt] at ({1.73+(\k-1)*0.48}, 2.62) {\c};
  \foreach \r [count=\i] in {We$\to$s.c.\,d., s.c.\,d.$\to$We, We$\to$China, China$\to$We, s.c.\,d.$\to$China}
    \node[anchor=east, font=\tiny] at (1.71, {2.46-(\i-1)*0.32}) {\r};
  \foreach \i/\k/\v in {1/1/88,1/2/3, 2/1/2,2/2/1, 3/1/5,3/2/41, 4/1/1,4/2/2, 5/1/2,5/2/7} {
    \pgfmathtruncatemacro{\sh}{\v*0.7}
    \ifnum\v>60
      \node[cellbase, fill=violet!\sh, text=white, font=\tiny\bfseries] at ({1.95+(\k-1)*0.48}, {2.46-(\i-1)*0.32}) {.\v};
    \else
      \node[cellbase, fill=violet!\sh] at ({1.95+(\k-1)*0.48}, {2.46-(\i-1)*0.32}) {.\ifnum\v<10 0\fi\v};
    \fi
  }
\end{scope}

\node[box, text width=11.8cm, align=left, fill=green!4, draw=green!40!black] (out) at (0,0.92)
  {\textbf{Output}: (We$_{[1,1]}$, faces, supply chain disruptions$_{[3,5]}$) kept at .88; (We, operates in, China) dropped at $.41 < \tau_R$.\\[1pt]
   {\color{green!35!black}\checkmark{} entities are word offsets \quad \checkmark{} a score and threshold per decision \quad \checkmark{} cost set by input length}};
\end{scope}
\end{tikzpicture}
\endgroup}
  \caption{One sentence, two extractors. (a)~An LLM writes normalized strings that must be found in the text again (\S\ref{sec:alignment}). (b)~\relex{} scores every span against each entity label, then each ordered pair of kept entities against each relation label. Scores are illustrative.}
  \label{fig:model}
\end{figure*}
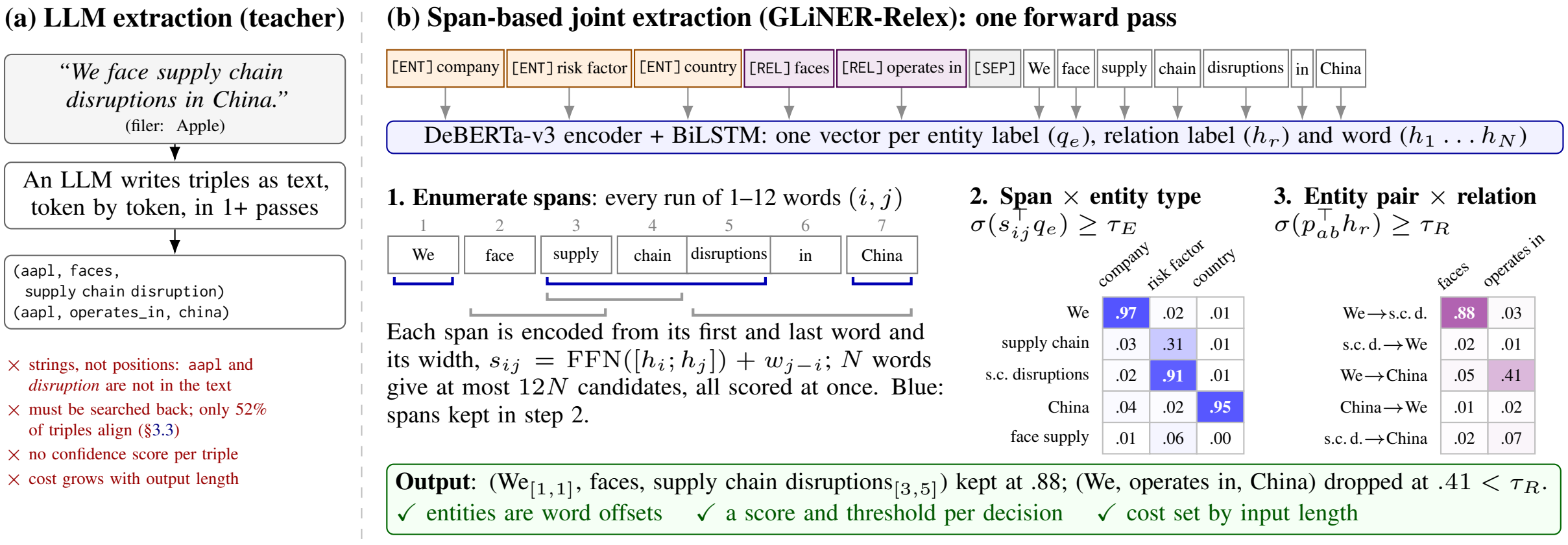

\relex{} encodes the sequence \texttt{[ENT]}~$e_1 \cdots$ \texttt{[REL]}~$r_1 \cdots$ \texttt{[SEP]}~$x$ with DeBERTa-v3-large and a BiLSTM.
Span vectors $s_{ij} = \mathrm{FFN}([h_i; h_j]) + w_{j-i}$ are scored against entity-label vectors $q_e$ as $\sigma(s_{ij}^\top q_e)$, and pair vectors $p_{ab} = \mathrm{MLP}([s_a; s_b])$ of kept entities against relation vectors as $\sigma(p_{ab}^\top h_r)$ (Figure~\ref{fig:model}).
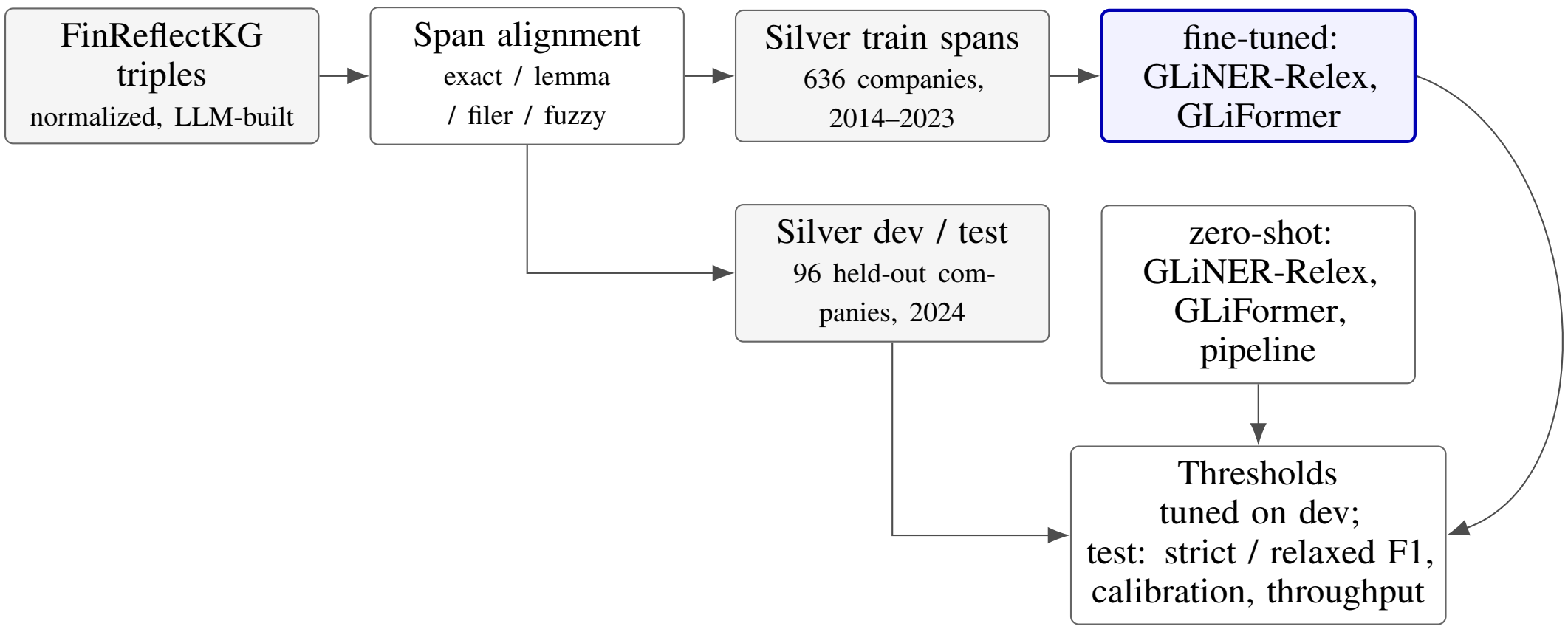
\begin{figure*}[t]
  \centering
  \begin{tikzpicture}[
  font=\small,
  box/.style={draw=black!60, rounded corners=2pt, align=center, minimum height=1.05cm, text width=2.55cm, fill=white},
  data/.style={box, fill=black!4},
  ours/.style={box, draw=blue!70!black, thick, fill=blue!5},
  arr/.style={-{Latex[length=2mm]}, black!70},
  node distance=0.55cm and 0.45cm
]
  \node[data] (kg) {\frkg{} triples\\\scriptsize normalized, LLM-built};
  \node[box, right=of kg] (align) {Span alignment\\\scriptsize exact / lemma / filer / fuzzy};
  \node[data, right=of align] (silver) {Silver train spans\\\scriptsize 636 companies, 2014--2023};
  \node[ours, right=of silver] (b1) {fine-tuned:\\\relex{}, \gliformer{}};
  \node[data, below=of silver] (test) {Silver dev / test\\\scriptsize 96 held-out companies, 2024};
  \node[box, below=of b1] (b0) {zero-shot: \relex{},\\\gliformer{}, pipeline};
  \node[box, below=of b0, text width=3.1cm] (eval) {Thresholds tuned on dev;\\ test: strict / relaxed F1,\\ calibration, throughput};

  \draw[arr] (kg) -- (align);
  \draw[arr] (align) -- (silver);
  \draw[arr] (align.south) |- (test.west);
  \draw[arr] (silver) -- (b1);
  \draw[arr] (b1.east) to[out=-20,in=20] (eval.east);
  \draw[arr] (b0) -- (eval);
  \draw[arr] (test.south) |- (eval.west);
\end{tikzpicture}
  \caption{Overview. \frkg{} triples (normalized LLM output) are aligned back to exact spans in their source chunks. Training companies (2014--2023) fine-tune two joint extractors on the same windows; 96 held-out companies (2024) provide development data for threshold tuning and the silver test set on which zero-shot and fine-tuned systems are scored.}
  \label{fig:pipeline}
\end{figure*}

\begin{table}[t]
\centering
\footnotesize
\setlength{\tabcolsep}{4pt}
\begin{tabular}{@{}lrrrr@{}}
\toprule
Split & Cos. & Windows & Ents. & Triples \\
\midrule
Train ('14--'23) & 636 & 76,217 & 432,317 & 358,880 \\
Dev ('24) & 47 & 1,138 & 6,596 & 5,530 \\
Test ('24) & 49 & 1,135 & 6,441 & 5,362 \\
\bottomrule
\end{tabular}
\caption{Silver data after risk-chunk selection, table removal, windowing and alignment. Counts are aligned \frkg{} entities and triples; companies do not overlap between splits.}
\label{tab:data}
\end{table}

\begin{table}[t]
\centering
\footnotesize
\setlength{\tabcolsep}{4pt}
\begin{tabular}{@{}ll@{}}
\toprule
\frkg{} code & Label given to the model \\
\midrule
\textsc{org} & company \\
\textsc{org\_gov} & government agency \\
\textsc{org\_reg} & regulator \\
\textsc{gpe} & country or region \\
\textsc{product} & product \\
\textsc{risk\_factor} & risk factor \\
\textsc{fin\_metric} & financial metric \\
\textsc{macro\_condition} & macroeconomic condition \\
\textsc{regulatory\_requirement} & regulation \\
\midrule
\textsc{faces} & faces \\
\textsc{negatively\_impacts} & negatively impacts \\
\textsc{impacts}, \textsc{impacted\_by}$^\dagger$ & impacts \\
\textsc{depends\_on} & depends on \\
\textsc{subject\_to} & subject to \\
\textsc{complies\_with} & complies with \\
\textsc{regulates} & regulates \\
\textsc{operates\_in} & operates in \\
\textsc{supplies} & supplies \\
\bottomrule
\end{tabular}
\caption{Risk-focused schema subset and the natural-language labels passed to every system. $^\dagger$Stored as \textsc{impacts} with head and tail swapped. Verb-form variants in the released data (e.g.\ \textsc{face}, \textsc{supply}) are mapped to these codes.}
\label{tab:schema}
\end{table}

\section{Shared adapter and merging}
\label{app:adapter}
The shared adapter is LoRA \citep{hu2022lora} of rank 16 and $\alpha{=}32$ on all 157 linear layers of the encoder and the two task heads (8.1M trainable parameters, 31\,MB), trained for 10 epochs with the \gliformer{} recipe on the four benchmarks' training splits, sampled with temperature 0.5, while each batch is drawn from \frkg{} training windows with probability 0.2 (replay; about 18K windows, a quarter of one \frkg{} epoch). The adapter starts from the \gliformer{} model fine-tuned on \frkg{}. Learning rate $10^{-4}$ or $2{\cdot}10^{-4}$; $3{\cdot}10^{-4}$ collapsed in long runs. Merging is done in weight space on the low-rank products: sum and scaling act on all layers; TIES \citep{yadav2023ties} replaces the sum in the entity head, the only part where the four changes overlap, keeping the top 20\% of each task's entries and electing signs per entry; RegMean \citep{jin2023regmean} solves a least-squares problem per linear layer from input Gram matrices of 500 \frkg{} and 250 benchmark training examples, with the \frkg{} side weighted by $a\in\{0.5,1,2,4\}$ and off-diagonal shrinkage 0.9 or none. All merge settings were selected on development data only (Table~\ref{tab:negative}).

\paragraph{Merging after training.}
Scaling the shared adapter down after training (WiSE-FT-style, \citealp{wortsman2022wiseft}) gives no useful middle point: at half strength 10-K is still at half and the benchmarks have lost 13 points (Figure~\ref{fig:tradeoff}).
RegMean, which merges each layer using the inputs it sees on 10-K and on the benchmarks, is clearly better than one scale: at a benchmark mean of 71 it keeps 17.4 of the 20.1 development points on 10-K, where one scale keeps 0.7; it still loses 2.7 points.
Merging four separately trained adapters is worse still: summed, merged with TIES or scaled, they lose most of FIRE and all of KPI-EDGAR (Table~\ref{tab:negative}), although their weight changes are nearly orthogonal; orthogonal weights are not independent functions.

\paragraph{General ability.}
Interpolating the weights \citep{wortsman2022wiseft} at 75\% of the \frkg{} change keeps 29.3 on 10-K and doubles BUSTER (8.4 to 17.4); at 50\%, FiNER-ORD zero-shot reaches 67.0, above GPT-4o (66.9). A removable \frkg{} LoRA adapter reaches 29.4.

\begin{table*}[t]
\centering
\footnotesize
\setlength{\tabcolsep}{4.2pt}
\resizebox{\textwidth}{!}{\begin{tabular}{@{}lccccccccc@{}}
\toprule
 & \multicolumn{2}{c}{10-K (silver test)} & FiNER-ORD & FIN & \multicolumn{2}{c}{FIRE} & KPI-EDGAR & & BUSTER \\
\cmidrule(lr){2-3}\cmidrule(lr){6-7}
System & triple F1 & $\Delta$ [95\% CI] & w-F1 & ent.\ F1 & ent.\ F1 & rel.\ F1 & rel.\ F1 & Mean & unseen \\
\midrule
\gliformer{} on \frkg{} (no benchmark training) & 31.1 & -- & 56.1 & 37.0 & 33.7 & 4.9 & 0.0 & 24.5 & 8.4 \\
\midrule
\multicolumn{10}{@{}l}{\emph{+ one shared LoRA adapter trained on the four benchmarks}} \\
\quad without \frkg{} replay & 0.0 & $-$31.1 & 82.6 & \textbf{84.1} & \textbf{87.6} & \textbf{68.7} & \textbf{29.3} & \textbf{66.2} & 23.9 \\
\quad 20\% \frkg{} replay, lr $10^{-4}$ & \textbf{30.6} & $-$0.6 [$-$1.2, 0.1] & 82.2 & 83.1 & 85.8 & 64.5 & 26.5 & 64.1 & \textbf{27.0} \\
\quad 20\% \frkg{} replay, lr $10^{-4}$, 20 epochs & 30.4 & $-$0.7 [$-$1.4, $-$0.1] & \textbf{82.5} & 83.2 & 87.1 & 68.1 & 27.9 & 65.4 & 16.9 \\
\quad 20\% \frkg{} replay, lr $2{\cdot}10^{-4}$ (\textbf{released}) & 29.9 & $-$1.2 [$-$1.9, $-$0.5] & 82.3 & 84.0 & 87.0 & 67.7 & 28.3 & 65.6 & 23.3 \\
\midrule
\multicolumn{10}{@{}l}{\emph{References}} \\
\relex{} on \frkg{} (lr $10^{-5}$, 2 seeds) & 28.8 & & -- & -- & -- & -- & -- & -- & -- \\
\gliformer{}, one model per benchmark & 0.8 & & 83.5 & 83.3 & 87.6 & 71.3 & 32.1 & 67.6 & 35.9 \\
Best published, one model per benchmark & -- & & 87.9$^\ddagger$ & 82.7 & 85.4 & 68.9 & 22.7 & -- & -- \\
\bottomrule
\end{tabular}}
\caption{All shared-adapter variants. Test scores, one seed (13); every choice was made on development data. $\Delta$: paired bootstrap against the \frkg{} model of the same seed (first row). Mean: FiNER-ORD, FIN, FIRE relations and KPI-EDGAR, each counted once. BUSTER (8-K entities) is never trained on and tests what the model keeps beyond the five training tasks. ``One model per benchmark'': the released \gliformer{} fully fine-tuned on each benchmark separately (Table~\ref{tab:transfer}); its 10-K and BUSTER scores are those of the released model without training. $^\ddagger$Fine-tuned RoBERTa under a more lenient word-level matching \citep{lu2025finner}; FIRE: best of standard and curriculum training \citep{hamad2024fire}. Bold: best among the adapter rows.}
\label{tab:variants}
\end{table*}

\begin{table}[t]
\centering
\footnotesize
\setlength{\tabcolsep}{2.8pt}
\begin{tabular}{@{}lccccc@{}}
\toprule
Dev F1 & FIRE & KPI & FiNER & FIN & 10-K \\
\midrule
\multicolumn{6}{@{}l}{\emph{Four separate adapters on the released model}} \\
each on its own benchmark & 72.8 & 33.8 & 92.6 & 96.9 & -- \\
sum (task arithmetic) & 5.3 & 0.0 & 71.8 & 82.2 & -- \\
TIES & 8.2 & 0.0 & 81.8 & 91.5 & -- \\
sum $\times$0.5 & 18.6 & 2.8 & 88.9 & 95.7 & -- \\
sum $\times$0.25 & 30.4 & 8.9 & 86.3 & 91.4 & -- \\
one adapter on all four & 69.3 & 39.8 & 91.5 & 95.8 & -- \\
\midrule
\multicolumn{6}{@{}l}{\emph{One adapter on the \frkg{} model, no replay}} \\
full adapter & 68.3 & 39.1 & 91.8 & 95.7 & 0.1 \\
scaled $\times$0.5 & \multicolumn{4}{c}{mean 60.3} & 11.3 \\
RegMean & \multicolumn{4}{c}{mean 71.1} & 17.4 \\
\midrule
\multicolumn{6}{@{}l}{\emph{One adapter on the \frkg{} model, 20\% replay}} \\
lr $2{\cdot}10^{-4}$ (released) & 68.1 & 39.5 & 90.7 & 96.0 & 19.7 \\
\bottomrule
\end{tabular}
\caption{What did not work. Development F1 (FIRE and KPI-EDGAR: relations; 10-K: strict triples on the first 500 development windows, 20.1 for the \frkg{} model alone). Merging separately trained adapters destroys the joint-extraction benchmarks, although their weight changes are nearly orthogonal (Table~\ref{tab:deltas}). Merging after training cannot keep 10-K and the benchmarks together; training with replay does.}
\label{tab:negative}
\end{table}

\section{Additional results}
\label{app:more}
\begin{figure}[h]
  \centering
  \includegraphics[width=\columnwidth]{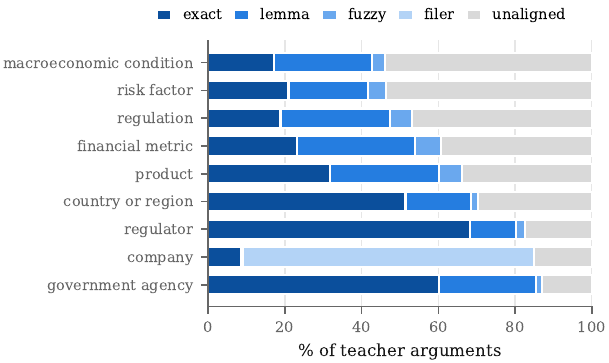}
  \caption{Share of \frkg{} triple arguments recovered by each alignment step, per entity type (2,000 sampled risk chunks).}
  \label{fig:alignment}
\end{figure}
\begin{table}[t]
\centering
\footnotesize
\setlength{\tabcolsep}{4pt}
\begin{tabular}{@{}lr@{}}
\toprule
Triple arguments, by first matching step & \% \\
\midrule
Exact (case-insensitive) & 18.3 \\
Lemma (singular/plural) & 14.3 \\
Filer rule (ticker $\rightarrow$ \emph{we/our/us}) & 35.8 \\
Fuzzy ($\geq 90$) & 2.9 \\
Not found within 12 words & 28.7 \\
\midrule
Triples with both arguments aligned & 51.6 \\
\bottomrule
\end{tabular}
\caption{Alignment of \frkg{} triples in 2,000 sampled risk chunks (2016, 2020, 2024; 86,594 arguments of 43,297 triples).}
\label{tab:alignment}
\end{table}

\begin{table}[t]
\centering
\footnotesize
\setlength{\tabcolsep}{3pt}
\resizebox{\columnwidth}{!}{\begin{tabular}{@{}lrrrrr@{}}
\toprule
 & & & \multicolumn{2}{c}{\relex{}} & \gliformer{} \\
\cmidrule(lr){4-5}\cmidrule(lr){6-6}
Type & Train & Ref. & 0-shot & 76K & 76K \\
\midrule
\multicolumn{6}{@{}l}{\emph{Entities}} \\
risk factor & 116K & 1,905 & 25.6 & \textbf{47.7} & 47.5 \\
financial metric & 103K & 1,331 & 27.8 & \textbf{40.1} & 39.9 \\
company & 77K & 1,162 & 30.3 & 94.9 & \textbf{95.5} \\
regulation & 64K & 947 & 34.0 & \textbf{49.6} & 48.1 \\
macroeconomic condition & 36K & 595 & 28.7 & \textbf{48.7} & 48.6 \\
country or region & 18K & 261 & 33.6 & 59.0 & \textbf{64.9} \\
product & 10K & 131 & 8.4 & 21.5 & \textbf{29.3} \\
regulator & 7.4K & 87 & 29.6 & 47.9 & \textbf{54.3} \\
government agency & 1.5K & 22 & 4.5 & 20.9 & \textbf{25.3} \\
\emph{all} & & 6,441 & 28.0 & 53.5 & \textbf{54.2} \\
\midrule
\multicolumn{6}{@{}l}{\emph{Triples, by relation}} \\
negatively impacts & 128K & 1,914 & 1.4 & 30.6 & \textbf{33.4} \\
impacts & 83K & 1,417 & 1.4 & 27.1 & \textbf{28.5} \\
subject to & 51K & 703 & 5.9 & \textbf{32.5} & 31.3 \\
depends on & 45K & 602 & 1.9 & 22.4 & \textbf{24.2} \\
faces & 26K & 346 & 3.0 & 15.8 & \textbf{17.8} \\
operates in & 16K & 229 & 11.1 & 54.5 & \textbf{62.7} \\
complies with & 5.8K & 107 & 2.1 & 21.2 & \textbf{22.4} \\
regulates & 3.7K & 38 & 0.0 & 6.8 & \textbf{12.2} \\
supplies & 1.3K & 6 & 0.0 & 3.5 & \textbf{11.8} \\
\emph{all} & & 5,362 & 2.9 & 28.0 & \textbf{31.0} \\
\bottomrule
\end{tabular}}
\caption{Strict F1 per entity type and per relation on the silver test set, tuned thresholds. Train: aligned examples in the all-data training set; Ref.: items in the test reference. 0-shot: the released \relex{}; 76K: fine-tuned on 76K windows; \relex{} pooled over 2 seeds, \gliformer{} pooled over 2 seeds. The best F1 of each row in bold.}
\label{tab:pertype}
\end{table}

\begin{table}[t]
\centering
\footnotesize
\setlength{\tabcolsep}{3pt}
\resizebox{\columnwidth}{!}{\begin{tabular}{@{}lccrr@{}}
\toprule
 & \multicolumn{2}{c}{Thresholds (ent.\,/\,rel.)} & \multicolumn{2}{c}{Triple F1} \\
\cmidrule(lr){2-3}\cmidrule(lr){4-5}
System & default & tuned & default & tuned \\
\midrule
\relex{} & 0.30\,/\,0.50 & 0.65--0.70\,/\,0.70 & 21.1 & 28.0 \\
\relex{}, lr $10^{-5}$ & 0.30\,/\,0.50 & 0.65--0.70\,/\,0.65 & -- & 28.8 \\
\gliformer{} & 0.50\,/\,0.50 & 0.35--0.55\,/\,0.60 & \textbf{28.9} & \textbf{31.0} \\
\bottomrule
\end{tabular}}
\caption{Effect of thresholds for the models fine-tuned on 76K windows: strict triple F1 on the silver test set with each model's default thresholds (\relex{}: \citet{stepanov2026relex}; \gliformer{}: 0.5 for both) and with thresholds tuned on development data (one pair per seed). Mean over seeds (\gliformer{} pooled over 2 seeds); best per column in bold.}
\label{tab:thresholds}
\end{table}

\begin{figure}[h]
  \centering
  \includegraphics[width=\columnwidth]{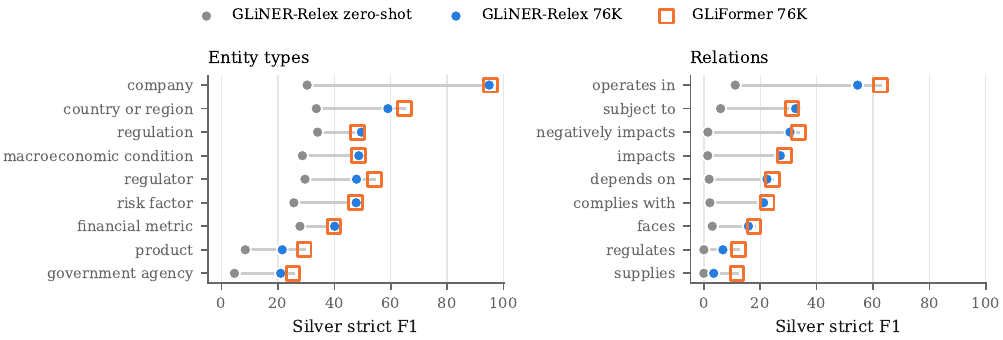}
  \caption{Strict F1 per entity and relation type for \relex{} zero-shot, \relex{} 76K and \gliformer{} 76K (seeds pooled).}
  \label{fig:pertype}
\end{figure}

\section{Related datasets and systems}
\label{app:related}
Table~\ref{tab:related} compares this work with the closest datasets and systems discussed in \S\ref{sec:background}.
\begin{table*}[t]
\centering
\resizebox{\textwidth}{!}{\begin{tabular}{@{}llllll@{}}
\toprule
Work & Text & Task & Entities given? & Human gold & Extractor \\
\midrule
FiNER-139 \citep{loukas2022finer} & 10-K / 10-Q & numeric NER (139 XBRL tags) & -- & yes & supervised BERT \\
KPI-EDGAR \citep{deusser2022kpiedgar} & 10-K & KPI--value joint NER+RE & no & yes & supervised \\
REFinD \citep{kaur2023refind} & 10-X & relation classification (22) & yes & yes & supervised / LLM \\
FinRED \citep{sharma2022finred} & news, calls & relation extraction & no & test only & supervised \\
\frkg{} \citep{arun2025finreflectkg} & 10-K & open KG triples (24 types) & no & no (LLM judge) & Qwen2.5-72B agent \\
FIRE \citep{hamad2024fire} & 10-K / 10-Q, news & joint NER+RE (13 / 18 types) & no & yes & supervised / LLM \\
\relex{} \citep{stepanov2026relex} & general web & joint NER+RE, zero-shot & no & benchmarks & 0.5B encoder \\
\gliformer{} \citep{stepanov2026gliformer} & general & multi-task IE, zero-shot & no & benchmarks & 0.4B encoder + 8 heads \\
\midrule
\textbf{This work} & 10-K & joint NER+RE, distilled & no & silver; 5 benchmarks & 467M and 501M encoders compared \\
\bottomrule
\end{tabular}}
\caption{Closest datasets and systems. This work is the only one that distills an LLM-built 10-K knowledge graph into compact end-to-end extractors and compares their architectures on the same data.}
\label{tab:related}
\end{table*}

\section{Error analysis details}
\label{app:breakdown}
Table~\ref{tab:errors} assigns every disagreement of the two 76K models with the silver reference to a category, and Table~\ref{tab:breakdown} splits their scores by the number of reference entities per window (\S\ref{sec:errors}).

\begin{table*}[t]
  \renewenvironment{table}[1][]{}{}\begin{minipage}[b]{0.485\textwidth}\begin{table}[t]
\centering
\footnotesize
\setlength{\tabcolsep}{2.5pt}
\begin{tabular}{@{}lrrrr@{}}
\toprule
 & \multicolumn{2}{c}{\relex{}} & \multicolumn{2}{c}{\gliformer{}} \\
\cmidrule(lr){2-3}\cmidrule(lr){4-5}
Error category & Count & \% & Count & \% \\
\midrule
\emph{Predicted, not in reference} & \emph{5,011} & & \emph{4,849} & \\
head and tail swapped & 32 & 0.6 & 29 & 0.6 \\
same args., other relation & 353 & 7.0 & 257 & 5.3 \\
other mention of the filer & 0 & 0.0 & 1 & 0.0 \\
span boundary (relaxed) & 102 & 2.0 & 170 & 3.5 \\
same spans, other entity type & 132 & 2.6 & 186 & 3.8 \\
both args.\ in ref., no triple & 558 & 11.1 & 526 & 10.8 \\
an argument not in reference & 3,834 & 76.5 & 3,680 & 75.9 \\
\midrule
\emph{In reference, not predicted} & \emph{3,675} & & \emph{3,488} & \\
an argument not predicted & 2,564 & 69.8 & 2,600 & 74.5 \\
both args.\ found, no relation & 1,112 & 30.2 & 889 & 25.5 \\
\bottomrule
\end{tabular}
\caption{Automatic error categories of \relex{} and \gliformer{}, both fine-tuned on 76K windows, on the silver test set (strict matching, tuned thresholds; triples per run and share of the block in \%, \relex{} pooled over 2 seeds, \gliformer{} pooled over 2 seeds). Each false positive gets the first category that applies, top to bottom.}
\label{tab:errors}
\end{table}
\end{minipage}\hfill
  \begin{minipage}[b]{0.485\textwidth}\begin{table}[h]
\centering
\footnotesize
\setlength{\tabcolsep}{2.6pt}
\begin{tabular}{@{}lrrrrrrrr@{}}
\toprule
 & & & \multicolumn{3}{c}{\relex{}} & \multicolumn{3}{c}{\gliformer{}} \\
\cmidrule(lr){4-6}\cmidrule(lr){7-9}
Ent. & Win. & Ref. & P & R & F1 & P & R & F1 \\
\midrule
3 & 17 & 3.1 & 15.8 & 18.3 & 17.0 & \textbf{18.2} & \textbf{19.2} & \textbf{18.7} \\
4 & 411 & 3.0 & 18.2 & 30.4 & 22.8 & \textbf{20.8} & \textbf{34.7} & \textbf{26.0} \\
5 & 291 & 4.0 & 21.6 & 30.3 & 25.2 & \textbf{25.7} & \textbf{36.4} & \textbf{30.1} \\
6 & 151 & 5.0 & 27.3 & 33.8 & 30.2 & \textbf{29.7} & \textbf{35.8} & \textbf{32.5} \\
7--8 & 151 & 6.5 & 32.2 & 31.5 & 31.8 & 32.2 & \textbf{32.4} & \textbf{32.3} \\
9+ & 114 & 10.2 & 37.4 & 32.8 & 34.9 & \textbf{40.5} & \textbf{36.0} & \textbf{38.1} \\
\bottomrule
\end{tabular}
\caption{Strict triple precision, recall and F1 on the silver test set by the number of reference entities per window (Ent.); Win.: windows; Ref.: reference triples per window. Both models fine-tuned on 76K windows, tuned thresholds; \relex{} pooled over 2 seeds, \gliformer{} pooled over 2 seeds. Higher value of each pair in bold.}
\label{tab:breakdown}
\end{table}
\end{minipage}
\end{table*}

\section{LLM-judged samples}
\label{app:judge}
Three samples were judged by Claude Opus 5.5 (\texttt{claude-opus-5-5}), each item against its full passage.
\textbf{Teacher triples} (\S\ref{sec:analysis}): 100 aligned teacher triples of the silver test split (random, seed 2026), labelled correct, reversed, misframed (the filer cast as impacting its own metric), wrong relation or unsupported, or unclear.
\textbf{False positives} (Appendix~\ref{sec:errors}): 100 of the 5,415 false positives of \relex{} 76K, seed 13 (random, seed 2027), labelled supported, misframed, reversed or not supported.
For these two samples the label definitions were stored with the verdicts; the full prompt wording was not archived.

\textbf{Unaligned triples} (\S\ref{sec:analysis}): 100 triples with at least one unaligned argument (random, seed 2026), drawn from the 2,000 profiled chunks (41,152 triples; 50.7\% aligned in this rerun of the profile, against 51.6\% in Table~\ref{tab:alignment}). The criteria were written before any item was read, and each verdict was recorded before the next item was shown:
\emph{C, correct}: the passage states the relation between the two arguments, in this direction; an argument may be reworded, normalized, lemmatized, abbreviated or the filer's ticker.
\emph{W, wrong}: the relation, its direction or an argument is not supported by the passage (an invented entity, a reversed or unrelated pair, the filer cast as harming its own metric without support).
\emph{U, unclear}: plausible, but the passage does not settle it.
Result: 48 C (95\% interval about 38--58), 40 W, 12 U.
All 14 triples from chunks without content (empty, a table of contents, a date or a heading) are W, and 14 other W reverse the direction or cast the filer as the cause.
Of the 122 unaligned arguments, 50 are rewordings of a span in the passage, 29 name the filer in a form the filer rule misses (garbled identifiers such as \emph{m} or \emph{ans}, or the full company name), 17 are abstract labels for a longer stretch, 23 are absent from the passage (all in W triples), and 3 fail on extraction noise such as broken spacing; none fails because of the 12-word limit.

\section{Example passages}
\label{app:examples}
Three test passages of held-out companies, picked from windows with high, medium and no strict agreement between \gliformer{} 76K (seed 13, tuned thresholds) and the aligned \frkg{} triples. Text abridged. \textbf{Both}: exact match; \textbf{\gliformer{} only} and \textbf{\frkg{} only} count as errors in all scores. Marks give our reading of the passage, not a human annotation: \checkmark{} supported by the text, ? debatable, $\times$ not supported.

\paragraph{High agreement (PAYX, F1 75).}
\emph{``\ldots Our services are subject to various laws and regulations, including \ldots the SECURE Act 2.0, data privacy regulations, and anti-money laundering rules. The growth of our international operations also subjects us to additional risks, such as compliance with foreign laws and regulations \ldots''} \\
\textbf{Both}: (\emph{our}, subject to, SECURE Act 2.0 / data privacy regulations / anti-money laundering rules). \\
\textbf{\gliformer{} only}: (\emph{our}, subject to, foreign laws) ? (a boundary miss). \\
\textbf{\frkg{} only}: (\emph{our}, subject to, foreign laws and regulations).

\paragraph{Medium agreement (SCHW, F1 36).}
\emph{``An internal issue or issues with vendor or industry systems \ldots could materially impact our operations \ldots staffing shortages, remote work \ldots our failure to meet client expectations could result in decreased client satisfaction \ldots Instances of fraud might negatively impact our reputation and client confidence \ldots''} \\
\textbf{Both}: (\emph{our}, negatively impacts, reputation / client confidence). \\
\textbf{\gliformer{} only}: (internal issue / staffing shortages / remote work / fraud, impacts, \emph{our}) \checkmark; (\emph{our}, negatively impacts, client satisfaction) \checkmark. \\
\textbf{\frkg{} only}: (\emph{our}, negatively impacts, service quality / client experience) ?.

\paragraph{No agreement (GS, F1 0).}
\emph{``\ldots if market and economic conditions deteriorate, and marketmaking activity levels decline, industry-wide investment banking volumes decline, or credit spreads \ldots tighten, net revenues in Global Banking \& Markets would likely be negatively impacted. \ldots if economic conditions deteriorate or if the creditworthiness of borrowers deteriorates, provision for credit losses would likely be negatively impacted.''} \\
\textbf{Both}: none. \\
\textbf{\gliformer{} only}: (\emph{our}, negatively impacts, economic conditions) $\times$; (\emph{our}, negatively impacts, creditworthiness of borrowers deteriorates) $\times$; (\emph{our}, negatively impacts, provision for credit losses) $\times$. \\
\textbf{\frkg{} only}: (market and economic conditions / marketmaking activity levels / investment banking volumes / credit spreads, negatively impacts, net revenues) \checkmark; (economic conditions, negatively impacts, provision for credit losses) \checkmark. \\
The model anchors every triple on the filer and misses relations between two metrics, the pattern it learned from the teacher's \textsc{negatively\_impacts} triples (\S\ref{sec:analysis}).

\end{document}